\documentclass[10pt,twocolumn,letterpaper]{article}

\usepackage[pagenumbers]{cvpr} 

\newcommand{\projecturl}{https://innerpieces.github.io/}
\usepackage{xspace}
\newcommand{\methodname}{\textsc{IPS}\xspace}
\newcommand{\methodnameFull}{\textsc{Inner PieceS}\xspace}

\definecolor{cvprblue}{rgb}{0.21,0.49,0.74}
\usepackage[pagebackref,breaklinks,colorlinks,allcolors=cvprblue]{hyperref}

\def\confName{CVPR}
\def\confYear{2027}

\title{\methodnameFull: Temporally Consistent Depth for Dynamic Regions via Piecewise-Rigid Motion Averaging}

\author{
  Adam Betis$^{1}$ \qquad Yoni Kasten$^{1,2}$\\
  $^1$Technion\quad
  $^{2}$NVIDIA Research
}

\begin{document}
\twocolumn[{%
\renewcommand\twocolumn[1][]{#1}%
\maketitle
\begin{center}
  \includegraphics[width=\textwidth]{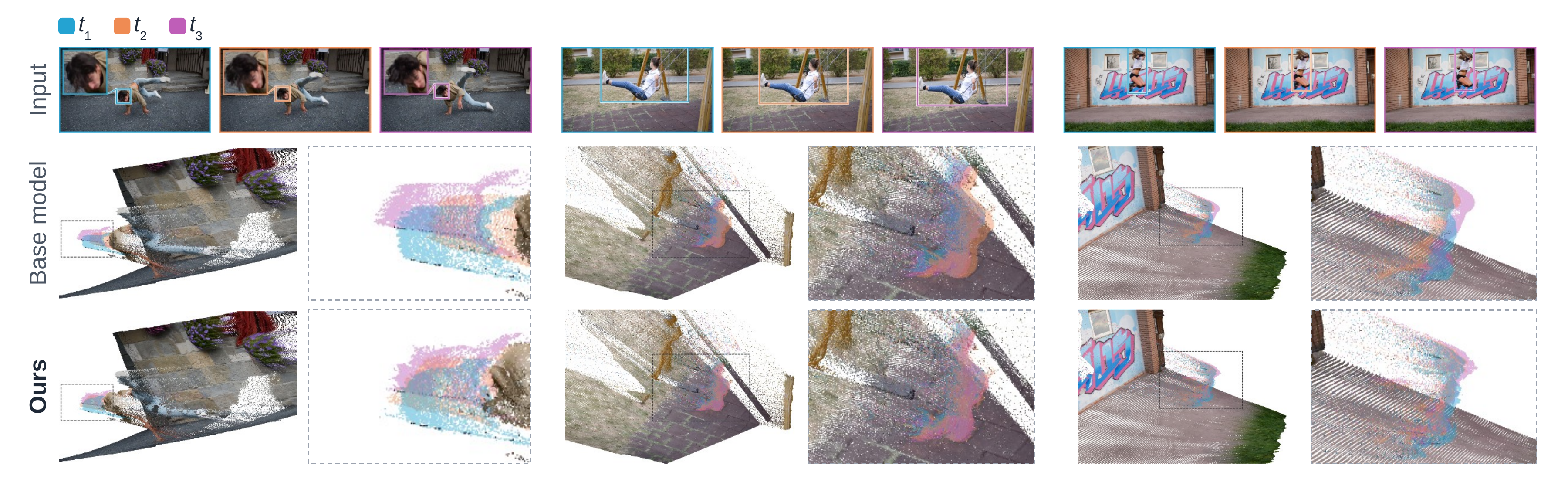}
  \captionof{figure}{\textbf{\methodname makes the depth of moving content temporally consistent.} On three real-world videos, we show three input frames $t_1$, $t_2$, $t_3$ (top), and the point clouds lifted from the depth of the base model (middle, details in \cref{sec:qualitative}) and of \methodname (bottom). The moving content of the three frames is overlaid in the colors of its frames, with a detail view of the dashed region on the right. With the base model, the points of the same moving object from different frames spread apart, because its depth changes between frames more than the object moves. \methodname brings them back together.}
  \label{fig:teaser}
\end{center}
}]
\maketitle

\begin{abstract}
    Applications such as 4D reconstruction and robotics require temporally consistent depth, especially on moving objects.
    Learning such depth, however, demands real-world 4D ground truth, which is hard to collect.
    As a result, existing methods remain inconsistent on moving content: feed-forward models produce fluctuating depth, while optimization-based methods stabilize mainly static backgrounds, leaving dynamic regions largely unconstrained.
    We present \methodnameFull (\methodname), a training-free, model-agnostic method that decomposes moving content into small pieces that move approximately rigidly.
    For each piece, IPS combines predicted depth with 2D tracks to estimate rigid motions between many frame pairs, makes these motions consistent via motion averaging, and uses them to robustly aggregate the depth that neighboring frames predict for each point.
    To measure temporal consistency, we compare predicted and ground-truth 3D displacements along point tracks, normalized by depth so that the error is unitless, which captures errors that per-frame depth metrics overlook. Applied to VGGT-$\Omega$, MegaSaM, and Depth Anything 3, IPS reduces consistency error in dynamic regions by 21--35\% on MPI Sintel and Dynamic Replica, while improving AbsRel in every setting, with clear qualitative gains on real-world videos. See our \href{\projecturl}{project page}.
\end{abstract}

\section{Introduction}
\label{sec:intro}
Applications such as 4D reconstruction and robotics require depth that is consistent over time. This matters most on moving objects, the people, animals and objects that are often the subject of interest, where depth that changes from frame to frame distorts their 3D shape and motion.

Achieving this is difficult for two reasons. Learning consistent depth for moving content requires real-world 4D ground truth, which is hard to collect. Geometry does not directly help either. A static point keeps its 3D position, so the cameras and its track determine where it lies in every frame, and the depths that different frames predict for it can be reconciled. A moving point lacks this constraint. Its track fixes only its image position, and its depth in each frame is given by that frame's prediction alone.

As a result, existing methods remain inconsistent on moving content. Feed-forward video models trained on limited dynamic data still produce fluctuating depth~\citep{hu2025depthcrafter,chen2025video}, including recent models that predict accurate depth and cameras~\citep{depthanything3,wang2026vggtomega}. Test-time optimization methods~\citep{luo2020consistent,kopf2021robust,li2025megasam} reconcile the predictions of different frames, but rely on the static constraint, so they exclude or down-weight moving content and leave its depth largely unconstrained. In both cases, the depth of a moving point changes between frames more than its motion explains, and its 3D points from different frames do not line up (\cref{fig:teaser}).

We present \methodnameFull (\methodname), a training-free, model-agnostic method that restores the missing constraint by approximating moving content with small, locally rigid pieces. For a piece visible in two frames, lifting its tracks with the depth of one frame and matching them to their 2D positions in the other gives a relative rigid motion of the piece. Since such motion relies on the depth of a single frame, the motions estimated from different frames disagree, and this disagreement directly reflects the temporal inconsistency of the depth. We reconcile them with motion averaging, the core of global structure from motion~\citep{govindu2004lie,martinec2007robust,pan2024global}, used here in reverse. The cameras are given by the base model, and the unknown is the rigid motion of each piece, which averaging estimates from all frame pairs at once.

These tools do not transfer directly to moving content. Each piece has its own scale, which we anchor to the base depth, and neighboring pieces constrain each other, which we exploit by grouping pieces that move together and linking those that meet at a joint. A temporal filtering then removes the remaining depth jitter along the viewing rays. Finally, rather than rendering depth from the estimated geometry, we use the motion to carry the original depth predictions of neighboring frames to each frame and correct it toward their median. This extends the depth filter of Robust CVD~\citep{kopf2021robust} from static to moving content and keeps the detail of the base prediction.

Evaluating such corrections requires a measure of temporal consistency on moving content. We compare the predicted and ground-truth 3D displacements of points along ground-truth correspondences, normalized by depth so that the error is unitless and comparable across datasets and base models, and relate this measure to existing ones.

Applied to VGGT-$\Omega$, MegaSaM and Depth Anything 3, \methodname reduces this consistency error by 21--35\% on MPI Sintel and Dynamic Replica, improving it on 151 of 153 model--clip pairs, while improving AbsRel in every setting. Our contributions are:
\begin{itemize}
    \item A training-free correction that makes the depth of moving content temporally consistent for any base model with depth and cameras, by aggregating the model's own predictions along an estimated piecewise-rigid motion.
    \item An adaptation of motion averaging to the moving pieces of a monocular video, with depth-anchored positioning, grouping and linking of pieces, and image-constrained pose smoothing.
          \item A unitless measure of the temporal consistency of depth on moving content, which compares predicted and ground-truth 3D displacements along ground-truth point tracks, normalized by depth.
\end{itemize}
\section{Related Work}
\label{sec:related_work}
\paragraph{Monocular and video depth.}
Single-image depth networks trained on large mixed datasets generalize well to in-the-wild images~\citep{yang2024depth, piccinelli2024unidepth, yin2023metric3d, yin2021learning}, but applied frame by frame they flicker. Video depth models address this with temporal attention or video diffusion priors~\citep{patil2020don, chen2025video, hu2025depthcrafter, shao2025learning}, or stabilize the output of a single-image model with a learned plug-in network~\citep{NVDSPLUS}; most predict relative depth without cameras. Recent feed-forward reconstruction models predict depth and cameras jointly from a whole video~\citep{depthanything3, wang2026vggtomega}, some trained on dynamic data to encourage consistent output~\citep{karaev2023dynamicstereo}. Yet, as our experiments show, their depth on moving content still flickers. IPS is training-free and applies on top of any base model that provides depth and cameras.

\paragraph{Temporal consistency in video depth.}
Test-time optimization methods make depth consistent across a video by fitting it to geometric constraints between frames. CVD~\citep{luo2020consistent} fine-tunes a depth network per video under flow-based reprojection constraints with known cameras. Robust CVD~\citep{kopf2021robust} jointly estimates cameras and a smooth per-frame depth correction, and obtains its final depth by pooling depths reprojected from neighboring frames. MegaSaM~\citep{li2025megasam} combines monocular depth priors with bundle adjustment and a consistent-video-depth optimization. All three treat the scene as rigid: moving content is excluded from their constraints or down-weighted, so its depth remains largely unconstrained. \citet{zhang2021consistent} address moving objects directly, fine-tuning a depth network per video together with a scene-flow network, at the cost of training per video and of a base network that can be fine-tuned, which is not practical with recent state-of-the-art networks with a very large parameter count~\citep{wang2026vggtomega,depthanything3}. Like these methods, we optimize at test time and take the cameras as given, here from the base model. Unlike them, we target the moving content itself with an explicit piecewise-rigid motion model, and correct the output of any base model without training.

\paragraph{Piecewise-rigid dynamic scenes.}
Rigidity is the classical constraint for recovering structure from motion~\citep{ullman1979interpretation}. Multibody structure from motion extends it to a few independently moving rigid objects~\citep{costeira1998multibody, ozden2010multibody}, but most dynamic scenes also deform. For these, rigidity is assumed only locally: a non-rigid scene is reconstructed as a collection of small rigid pieces, from triangles of tracked points~\citep{taylor2010non} to segments or superpixels that are rigid, and often planar, over short time spans~\citep{russell2014video, kumar2019superpixel}. These methods recover structure from image motion alone. We use local rigidity in the same spirit, but on top of a learned depth prediction: each small patch moves rigidly in every frame, while local planarity serves only to denoise the depth with which its motion is estimated.


\paragraph{Motion averaging.}
Motion averaging estimates absolute motions that agree with many pairwise relative ones~\citep{govindu2004lie}; rotation averaging is its best-studied case~\citep{martinec2007robust, hartley2013rotation}, and positions then follow from translation averaging~\citep{wilson2014robust} or, in GLOMAP~\citep{pan2024global}, from a global positioning that solves for cameras and points jointly. The same machinery registers multiple 3D scans~\citep{6459594} and, through synchronization, segments a few rigidly moving bodies and estimates their motions across scans or frames~\citep{Arrigoni_2019_ICCV, arrigoni2022multi, huang2021multibodysync}. We apply motion averaging in a different setting: to the motions of many small patches in a monocular video, with cameras given by the base model and depth from a learned prediction, and use the recovered motions to make that prediction temporally consistent.

\begin{figure*}
  \centering
  \includegraphics[width=\textwidth]{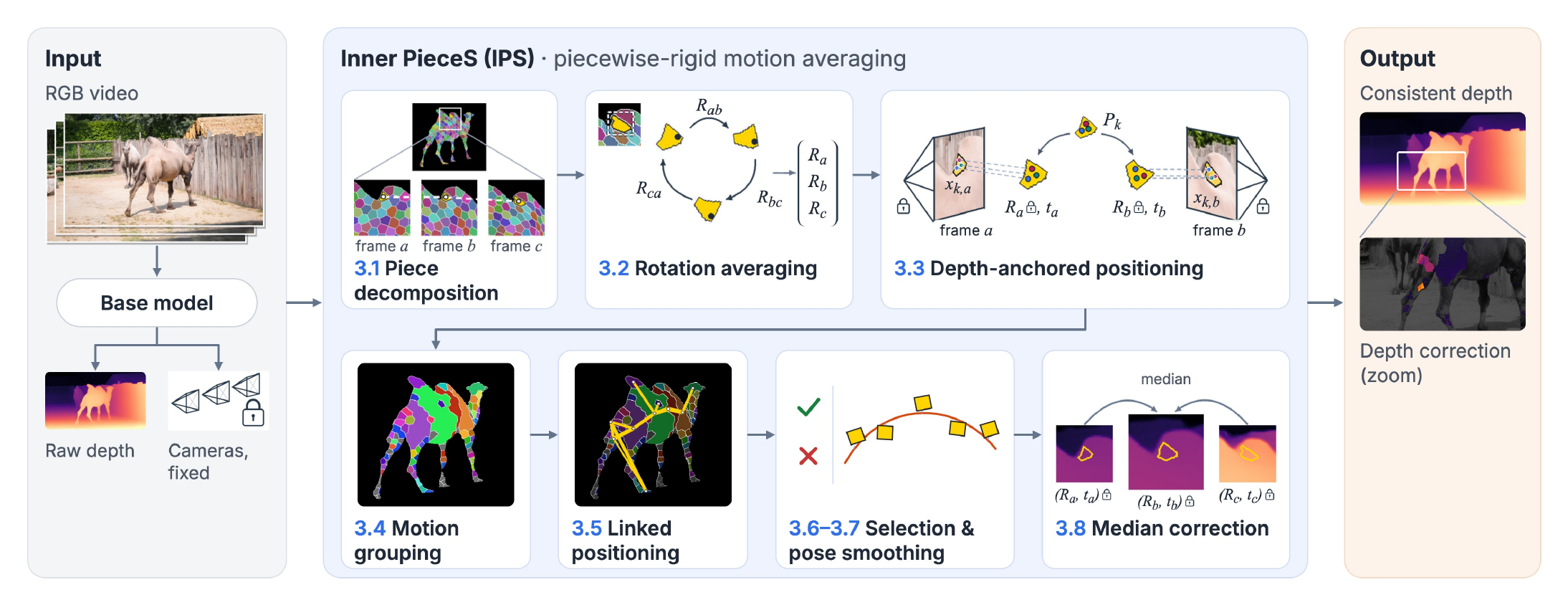}
\caption{\textbf{Overview of \methodname.} Given the depth and fixed cameras of a base model, \methodname estimates a rigid motion per piece of the moving content and uses it to correct the depth (steps 3.1--3.8 of \cref{sec:methods}). Shown on the DAVIS camel video with MegaSaM, following one piece (yellow); locks mark quantities that are fixed. Steps 3.3 and 3.6--3.7 are schematic.}
  \label{fig:pipeline}
\end{figure*}
\section{Method}
\label{sec:methods}
Given ordered RGB frames $\mathcal{V}=\{F_i\in \mathbb{R}^{H\times W\times 3}\}_{i=1}^T$, a base model predicts a dense depth map $\hat{d}\in \mathbb{R}^{T\times H\times W}$ and cameras, with intrinsics $K_i$ and camera-to-world poses $\mathbf{G}_i=(Q_i, c_i)\in \mathbf{SE}(3)$. We write $z$ for the values of $\hat{d}$ at individual pixels and tracks. Our goal is a corrected depth map $D$ that improves the temporal consistency of moving content without degrading the individual frames, leaving the static scene unchanged.

We approximate moving content by locally rigid pieces whose identity persists throughout the video (\cref{subsec:init}). For a piece visible in frames $a$ and $b$, lifting its tracks with the depth of frame $a$ and matching them to their 2D positions in frame $b$ gives a relative rigid motion $M_{ab}=(R_{ab},t_{ab})\in\mathbf{SE}(3)$ of the piece, after removing the camera motion. The depth of frame $b$ likewise gives $M_{ba}$. With consistent depth, the two would satisfy $M_{ba}M_{ab}=I$, and the motions would compose to the identity around every cycle, $M_{ca}M_{bc}M_{ab}=I$. Inconsistent depth violates both. Unlike in structure from motion, where each pair yields one relative motion and $M_{ba}=M_{ab}^{-1}$ holds by construction, our cameras are given and the motions disagree even on a single pair. Averaging therefore reconciles the depth predictions of all frames into one rigid motion of the piece per frame, $M_a=(R_a,t_a)$.

We average the rotations directly (\cref{subsec:rotation_averaging}). We then recover the translations jointly with one canonical 3D point per track, anchoring each piece to the base depth so that it keeps the scale of the base prediction (\cref{subsec:positioning}). Neighboring pieces that move as one rigid part share a single motion (\cref{subsec:motion_grouping}), and neighboring groups are linked so that they do not drift apart (\cref{subsec:linked_positioning}). Each piece then keeps a shared motion only where it explains its own tracks (\cref{subsec:gate}). A temporal filtering of its motion then removes the remaining depth jitter along the viewing rays (\cref{subsec:pose_smoothing}). Finally, we use the motion to correct the model's own predictions (\cref{subsec:tmc}). \Cref{fig:pipeline} gives an overview.

\subsection{Piece Decomposition}
\label{subsec:init}
Our goal is to split the moving content into small pieces, each represented by an approximately rigid group of point tracks that keeps its identity throughout the video.

We first compute a mask of the moving content. Open-vocabulary object detection~\citep{liu2024grounding} proposes candidate objects, which SAM2~\citep{ravi2025sam} segments across frames and CLIP~\citep{radford2021learningtransferablevisualmodels} verifies. We keep those whose point tracks still move after compensating for camera motion with VGGT-$\Omega$~\citep{wang2026vggtomega}. We then track a dense grid of points inside the mask with AllTracker~\citep{harley2025alltracker}, which gives the 2D position of each point in every frame where it is visible. Queries are placed in several frames so that regions appearing later in the video are also tracked. Masks and tracks are computed once and shared by all base models, and no ground-truth mask is used.



Next, we cluster the tracks into pieces with k-means on image position, color and depth over all frames, so that each track keeps one piece label throughout the video, and each pixel takes the label of its nearby tracks. Since predicted depth tends to blend foreground and background values at object boundaries~\citep{bian2026modeling}, we also refine the depth near the mask boundary and use it only for motion estimation. See further details in \cref{supp:init}.

\subsection{Rotation Averaging}
\label{subsec:rotation_averaging}
Our goal is to estimate, for every piece, one rotation per frame that agrees with all of its pairwise rotations.

We first select the \emph{canonical tracks} of each piece, tracks that stay on the piece in at least two frames. Each of them follows a single 3D point fixed on the piece. Since the depth at a single track is noisy, we also fit a plane to the refined depth of the piece in every frame and use it as a denoised depth measurement. These local planes are used only to estimate motion and never to render the output.

Next, we build a frame graph for each piece. Its nodes are the frames in which the piece appears, and two frames are connected if they share enough canonical tracks. For every edge $(a,b)$, we lift the tracks to 3D with the depth of frame $a$ and estimate the relative motion $M_{ab}$ from their 2D positions in frame $b$, using RANSAC SQPnP~\citep{terzakis2020consistently}. After removing the camera motion, we keep its rotation $R_{ab}$. This rotation depends on the depth of frame $a$ only. Edges that start from different frames therefore rely on different depths, and their rotations do not agree. This disagreement is a direct signal of the temporal inconsistency of the depth, and resolving it is a first step toward consistent depth.

Finally, we find the absolute rotations $R_a$ that best agree with all relative rotations, by minimizing
\begin{equation}
    \sum_{(a,b)\in E} \left\| R_b - R_{ab} R_a \right\|_F^2
    \label{eq:rotation_averaging}
\end{equation}
over $R_a\in\mathbf{SO}(3)$, where $E$ is the set of edges. The resulting rotations combine the depth of all frames into one consistent estimate. Following \citet{martinec2007robust}, we solve a spectral relaxation of this problem and express all rotations relative to the earliest frame of the piece. The same averaging is later applied to groups of pieces (\cref{subsec:motion_grouping}). See further details in \cref{supp:rotation_averaging}.

\subsection{Depth-Anchored Positioning}
\label{subsec:positioning}
Let $\mathcal{A}$ be the set of frames in which a piece appears. Given its absolute rotations $\{R_a\}_{a\in\mathcal{A}}$, we complete its rigid motion by recovering its translations $\{t_a\}_{a\in\mathcal{A}}$, together with canonical 3D points that explain both the 2D tracks and the depth of the base model. Each canonical track $k$ is a single point $P_k$, fixed in the piece's own frame and shared by all frames. In frame $a$, it lies at $X_{k,a}=R_aP_k+t_a$ in world coordinates, with $t_a=0$ at the earliest frame, and at
\begin{equation}
    X^{c}_{k,a} = Q_a^\top\left(R_a P_k + t_a - c_a\right)
    \label{eq:rigid_transform_canonical}
\end{equation}
in the coordinates of camera $a$. Note that only $t_a$ and $P_k$ are unknown here, since the camera $(Q_a,c_a)$ and the rotation $R_a$ are given.

If track $k$ is observed at pixel $x_{k,a}$, its unit viewing ray in camera $a$ is
\begin{equation}
    u_{k,a}=\frac{K_a^{-1}\tilde{x}_{k,a}}{\|K_a^{-1}\tilde{x}_{k,a}\|_2},
    \qquad \tilde{x}_{k,a}=\begin{bmatrix}x_{k,a}\\1\end{bmatrix}.
    \label{eq:unit_ray}
\end{equation}
The point $X^{c}_{k,a}$ should lie on this ray, and its depth $[X^{c}_{k,a}]_z$ should agree with the base model's depth. We express these two conditions as
\begin{equation}
    \begin{aligned}
        E_{\mathrm{ray}} &= \sum_{k,a} w_{k,a}\,\rho\!\left(\frac{1}{\sigma_b}\left\|u_{k,a}-\lambda_{k,a}X^{c}_{k,a}\right\|_2\right),\\
        E_{\mathrm{depth}} &= \sum_{k,a} w_{k,a}\,\rho\!\left(\frac{1}{\sigma_d}\log\frac{[X^{c}_{k,a}]_z}{z^0_{k,a}}\right),
    \end{aligned}
    \label{eq:positioning_energy}
\end{equation}
where $\lambda_{k,a}\ge 0$ is a free scale, eliminated in closed form, and $z^0_{k,a}$ is the depth of the local plane at $x_{k,a}$ (\cref{subsec:rotation_averaging}). We minimize $E_{\mathrm{ray}}+E_{\mathrm{depth}}$ over $P_k$ and $t_a$, subject to positive depths, with the pseudo-Huber loss $\rho$, observation weights $w_{k,a}$ and noise levels $\sigma_b,\sigma_d$.

The ray term $E_{\mathrm{ray}}$ is inspired by the global positioning of GLOMAP~\citep{pan2024global}, which uses the same residual to estimate camera positions and 3D points jointly, with the rotations fixed. Here, the piece is static in its own frame and each frame acts as a virtual camera, with $t_a$ in the role of the camera position. The rays alone, however, fix each piece only up to scale and barely constrain its distance to the camera. $E_{\mathrm{depth}}$ supplies both from the base depth and, since the points $P_k$ are shared, averages the depth of all frames into one rigid shape. Each frame's distance still follows mostly its own depth, which pose smoothing addresses (\cref{subsec:pose_smoothing}). The same objective is later solved for groups of pieces (\cref{subsec:motion_grouping}) and across groups (\cref{subsec:linked_positioning}), with further details in \cref{supp:positioning}.

\subsection{Motion Grouping}
\label{subsec:motion_grouping}
So far, each piece received its own averaged motion, solved independently of its neighbors, although neighboring pieces often constrain each other. In particular, rigidity frequently extends over several pieces, for instance over a whole limb. We therefore let neighboring pieces that move together share a single motion, whose pooled tracks cover a larger part of the object and constrain it more strongly than the tracks of one piece.

We first test which neighboring pieces can share a motion. Since a rigid motion preserves distances, two touching pieces are compatible only if the distance between their 3D centers stays nearly constant over their common frames. We then merge compatible pieces greedily into motion groups, requiring the pieces of a group to be pairwise compatible and capping the group size. Finally, we estimate one motion per group by repeating rotation averaging (\cref{subsec:rotation_averaging}) and positioning (\cref{subsec:positioning}) on the pooled tracks of its pieces. This group motion replaces the averaged motion of a piece only if it explains the piece's own tracks about as well (\cref{subsec:gate}). See further details in \cref{supp:motion_grouping}

\subsection{Linked Positioning}
\label{subsec:linked_positioning}
Grouping fixes all distances within a group, but different groups are still solved independently. This often breaks relations that hold without a shared rigid motion. For example, two limbs connected by a joint move differently, yet points on both sides of the joint keep their distance. We couple such groups with \emph{material links}.

Links are not imposed on every touching pair. For two touching pieces in different groups, we consider a few candidate pairs of canonical tracks, one on each piece, and keep only those whose distance in the base depth, measured through the local planes, stays nearly constant over their common frames. Pieces without such pairs remain unlinked. A link fixes only this distance, so the two parts may still rotate relative to each other.

We then solve positioning a third time, now for all groups of a connected neighborhood jointly, starting from the group solutions with the rotations fixed, and add to their $E_{\mathrm{ray}}+E_{\mathrm{depth}}$ (\cref{eq:positioning_energy}) the term
\begin{equation}
    E_{\mathrm{link}} = \sum_{\ell}\sum_{a} w_\ell\,\rho\!\left(\frac{\log\|X_{k,a}-X_{k',a}\|_2-\eta_\ell}{\sigma_\ell}\right),
    \label{eq:e_link}
\end{equation}
where each link $\ell=(k,k')$ joins tracks $k$ and $k'$, $X_{k,a}=R_aP_k+t_a$ uses the motion of the group of track $k$, $w_\ell,\sigma_\ell$ are a weight and a noise level, and $\eta_\ell$ is a free log distance shared by all frames. Since one $\eta_\ell$ must fit every frame, $E_{\mathrm{link}}$ penalizes how much the distance varies over time, but not its value. As for groups, a piece adopts the linked solution only if it explains its own tracks (\cref{subsec:gate}). See further details in \cref{supp:linked_positioning}

\subsection{Motion Selection}
\label{subsec:gate}
Grouping and linking make the motion of a piece more stable, but they can also make it wrong when they join parts that do not move together. A wrong shared motion would corrupt the depth of the whole piece, so we decide for each piece which motion to trust. Each piece has two candidate motions, its own, solved from its tracks alone (\cref{subsec:positioning}), and the shared one from its group and links (\cref{subsec:linked_positioning}). We first discard any motion that places points of the piece behind the camera. We then keep the shared motion only if it explains the tracks of the piece about as well as its own motion, measured by their reprojection error. Otherwise we fall back to its own motion, and if neither survives, we leave the base depth of the piece unchanged (\cref{subsec:tmc}). This test rarely changes the average result, but it prevents occasional failures (\cref{supp:gate}).

\subsection{Temporal Pose Smoothing}
\label{subsec:pose_smoothing}
After motion selection, the shape and rotation of each piece are averaged over all frames, and positioning constrains its translations through parallax, as translation averaging does in structure from motion. For a small piece, this parallax is small, so the translation along the viewing rays remains poorly constrained, as depth is in low-parallax reconstruction. Along this direction, positioning relies mostly on the depth anchors of each frame (\cref{subsec:positioning}), which still carry part of the base model's flicker.

We reduce this residual with a small temporal filtering of the pose $(R_a,t_a)$ of each piece. For every frame, we fit a local quadratic over the neighboring frames to the trajectory of the piece's center and to its rotation, and take its value at that frame as the smoothed pose. The canonical points are not smoothed and move with the pose, so the shape of the piece is unchanged. Since the tracks already fix a smooth image trajectory of the piece, the smoothed pose differs mainly in the distance to the camera. To keep the tracks explained, we interpolate between the current pose ($f=0$) and the smoothed one ($f=1$), using the largest $f$ for which the projections of the tracks move by at most a few pixels. See further details in \cref{supp:pose_smoothing}

\subsection{Temporal Median Correction}
\label{subsec:tmc}
\begin{figure}[t]
  \centering
   \includegraphics[width=0.8\linewidth]{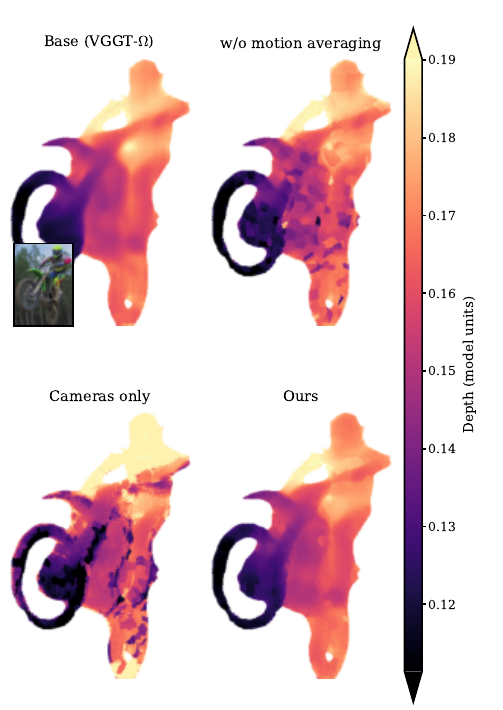}

   \caption{We compare the effects of interpolating depth from multiple frames using different motion estimates on dynamic content from an in-the-wild video in DAVIS~\citep{Perazzi2016}. Top left is the base depth prediction from VGGT-$\Omega$~\citep{wang2026vggtomega}, top right is using relative motion parameters (w/o motion averaging), bottom left is using camera poses~\citep{kopf2021robust}, bottom right is our final output. Out of all interpolations, ours is clearly the only one to not break dynamic depth.}
   \label{fig:motion_projection}
\end{figure}

The estimated motion could be used to render the depth directly, \eg from a plane per piece posed by its motion. Such rendered depth already improves consistency, but it inherits the bias of the plane fits, removes non-planar detail of the base model, and can leave depth discontinuities between neighboring pieces, since nothing forces their planes to meet (\cref{fig:rendering}). 
Instead, we use the averaged motion to aggregate the original depth robustly across frames. This is inspired by the geometry-aware depth filter of Robust CVD~\citep{kopf2021robust}, which aggregates depths from neighboring frames transferred with the camera poses, and is therefore valid only for static content (see ~\cref{fig:motion_projection}). We extend it to moving content by transferring the depths of each piece with its own motion.

We first collect, for a track $\tau$ and a frame $a$, the depth that each neighboring frame $s$ predicts for it. We lift the original depth $z_{\tau,s}$ to 3D, move the point to frame $a$ with the motion $M_aM_s^{-1}$ of its piece, and read its depth $\hat{z}_{\tau,s\to a}$ in camera $a$. Next, we correct the depth of the track toward the median of these predictions over the frames within $\pm h$ of $a$, including $a$ itself,
\begin{equation}
    \Delta_{\tau,a}=\log\frac{\operatorname{median}_{|s-a|\le h}\,\hat{z}_{\tau,s\to a}}{z_{\tau,a}} .
    \label{eq:tmc_correction}
\end{equation}
Finally, we interpolate these corrections from the tracks to all pixels of the piece and apply them to the original depth of each pixel (\cref{supp:tmc}). Interpolating corrections rather than depths preserves the detail of the original depth between tracks. Where no selected motion or nearby track exists, the output equals the original depth.

\section{Evaluation}
\label{sec:eval}

\paragraph{Depth accuracy.}
\label{eval:accuracy}
Following the evaluation of \citet{li2025megasam}, we report AbsRel, logRMSE and $\delta_{1.25}$ after aligning each video's prediction to the ground truth with a single median-based scale and shift; per-frame alignment would hide temporal errors. Only pixels with ground-truth depth between 0.1 and 100 are scored, inside the predicted dynamic mask where our method acts (ground-truth dynamic region in \cref{supp:dynamic_mask}).

\paragraph{Temporal consistency.}
\label{eval:consistency}
Per-frame accuracy does not reveal whether depth is stable over time. We therefore compare the 3D displacement of each point between two frames in the prediction and in the ground truth. Let a ground-truth correspondence carry a point from pixel $\mathbf{x}$ in frame $t$ to $\mathbf{x}'$ in frame $t+g$, let $\mathbf{X},\mathbf{X}'$ be its ground-truth 3D positions in the respective camera coordinates, and let $\hat{\mathbf{X}},\hat{\mathbf{X}}'$ be the positions lifted with the evaluated depth, all with the ground-truth intrinsics. The consistency error is
\begin{equation}
    e_g(\mathbf{x}) = \frac{\big\|(\hat{\mathbf{X}}'-\hat{\mathbf{X}})-(\mathbf{X}'-\mathbf{X})\big\|_2}{Z},
    \label{eq:abs_cons}
\end{equation}
the norm of the difference between the predicted and true displacements, divided by the ground-truth depth $Z$ of $\mathbf{x}$, which makes it unitless and comparable across scenes, datasets and base models. Since each point is expressed in the coordinates of its own camera, the displacement includes the camera motion, and $e_g$ compares how the point moves relative to the camera in the prediction and in the ground truth. Predicted and true points lie on the same rays, so $e_g$ depends on depth alone. It vanishes for the true depth and penalizes changes of the depth error between the two frames, such as flicker and drift. It uses no predicted cameras, so it measures the consistency of the depth independently of the cameras, which \methodname keeps fixed. Predictions are aligned by a single median scale per video, since a shift would alter the 3D displacements and per-frame alignment would remove flicker. We discard correspondences that are occluded or invalid in any intermediate frame, and points near the silhouette of the evaluated region, where correspondences across the boundary are ill-defined. Averaging $e_g$ over all points and frame pairs of a video gives one number per frame gap $g$, the \emph{mean absolute consistency error} mACE$_g$. Small gaps measure flicker between neighboring frames and larger gaps measure errors that change slowly; we report $g=1$ in the main results and $g\in\{1,4\}$ in the ablations.

Other measures of video depth consistency were designed for different settings. TEPE~\citep{karaev2023dynamicstereo} compares changes of disparity at a fixed pixel, flow-warping errors (OPW)~\citep{wang2022less, NVDSPLUS} compare a prediction with itself along the optical flow, and TAE~\citep{chen2025video} and MFC~\citep{shao2025learning} reproject depth between frames with ground-truth cameras. \cref{supp:consistency_metrics} discusses how these measures differ from ours on moving content and compares them on our benchmarks.
\section{Experiments}
\label{sec:experiments}

\subsection{Benchmarks and Models}
\label{subsec:benchmarks}
\paragraph{Benchmarks.}
\textbf{MPI Sintel}~\citep{Butler:ECCV:2012} contains synthetic videos of 20--50 frames with complex motion and ground-truth depth, cameras and optical flow. We use the 22 training sequences with moving content. \textbf{Dynamic Replica}~\citep{karaev2023dynamicstereo} contains synthetic indoor videos of people and animals with ground-truth depth and 3D point trajectories. Since its test and validation splits contain few clips with substantial object motion, we select 29 windows of 50 frames from its training split, one per clip, using only ground-truth properties (coverage and motion of moving objects, completeness of the depth). Dynamic Replica is part of VGGT-$\Omega$'s training data, which favors the base prediction and makes it a demanding test for our correction.

\paragraph{Base models.}
We apply \methodname to three base models, each with its own depth and cameras. \textbf{MegaSaM}~\citep{li2025megasam} refines monocular depth priors by bundle adjustment and down-weights moving content, which is therefore the least constrained part of its output. \textbf{Depth Anything 3}~\citep{depthanything3} (DA3-Nested) and \textbf{VGGT-$\Omega$}~\citep{wang2026vggtomega} predict depth and cameras feed-forward, and VGGT-$\Omega$ is the most accurate of the three on our benchmarks. All base models share the same masks and tracks (\cref{subsec:init}).

\subsection{Quantitative Results}
\label{subsec:quantitative}
\Cref{tab:quantitative} reports accuracy and consistency on both benchmarks. We evaluate against the predictions of the base models and \citet{NVDS}'s stabilizer applied to the base models. \methodname reduces the consistency error by 21--35\% in every setting and on 151 of the 153 model--clip pairs, including the most consistent base model, VGGT-$\Omega$, on Dynamic Replica, which is part of its training data. Accuracy is preserved: AbsRel improves by 0.7--3.9\% and logRMSE by 0.2--2.2\%, while $\delta_{1.25}$ changes by at most 0.4 points.


\begin{table*}
    \caption{Accuracy and temporal consistency on Sintel (22 clips) and Dynamic Replica (29 clips) inside the predicted dynamic mask. Accuracy after per-video scale-and-shift alignment; consistency as mACE at frame gap 1. We compare to \citet{NVDS} as a baseline and not \citet{NVDSPLUS} since its code is not released.}
    \label{tab:quantitative}
    \centering
    \small
    \begin{tabular}{@{}llrrrrrrrr@{}}
      \toprule
       & & \multicolumn{4}{c}{Sintel} & \multicolumn{4}{c}{Dynamic Replica} \\
      \cmidrule(lr){3-6}\cmidrule(lr){7-10}
      Model & & AbsRel$\downarrow$ & logRMSE$\downarrow$ & $\delta_{1.25}\uparrow$ & mACE$\downarrow$ & AbsRel$\downarrow$ & logRMSE$\downarrow$ & $\delta_{1.25}\uparrow$ & mACE$\downarrow$ \\
      \midrule
      {VGGT-$\Omega$} & Raw & 0.0365 & 0.0705 & \textbf{98.47} & 0.01549 & 0.0428 & 0.0659 & 98.13 & 0.01285 \\
      & + NVDS & 0.1104 & 0.1600 & 87.20 & 0.03481 & 0.1186 & 0.1634 & 86.76 & 0.02423 \\
      & {\scriptsize $\Delta$} & {\scriptsize $+202.1\%$} & {\scriptsize $+127.0\%$} & {\scriptsize $-11.27$} & {\scriptsize $+124.7\%$} & {\scriptsize $+177.0\%$} & {\scriptsize $+147.9\%$} & {\scriptsize $-11.38$} & {\scriptsize $+88.6\%$} \\
       & + IPS & \textbf{0.0351} & \textbf{0.0704} & 98.45 & \textbf{0.01188} & \textbf{0.0423} & \textbf{0.0657} & \textbf{98.14} & \textbf{0.00993} \\
       & {\scriptsize $\Delta$} & {\scriptsize $-3.9\%$} & {\scriptsize $-0.2\%$} & {\scriptsize $-0.03$} & {\scriptsize $-23.3\%$} & {\scriptsize $-1.2\%$} & {\scriptsize $-0.4\%$} & {\scriptsize $+0.01$} & {\scriptsize $-22.7\%$} \\
      \midrule
      {DA3-Nested} & Raw & 0.1282 & 0.1812 & 87.47 & 0.03140 & 0.0676 & 0.0940 & 95.78 & 0.01801 \\
       & + NVDS & 0.1614 & 0.2160 & 80.64 & 0.04084 & 0.1258 & 0.1705 & 86.18 & 0.02587 \\
        & {\scriptsize $\Delta$} & {\scriptsize $+25.9\%$} & {\scriptsize $+19.2\%$} & {\scriptsize $-6.83$} & {\scriptsize $+30.1\%$} & {\scriptsize $+86.2\%$} & {\scriptsize $+81.3\%$} & {\scriptsize $-9.60$} & {\scriptsize $+43.7\%$} \\
       & + IPS & \textbf{0.1272} & \textbf{0.1802} & \textbf{87.85} & \textbf{0.02315} & \textbf{0.0666} & \textbf{0.0929} & \textbf{95.86} & \textbf{0.01171} \\
       & {\scriptsize $\Delta$} & {\scriptsize $-0.7\%$} & {\scriptsize $-0.6\%$} & {\scriptsize $+0.38$} & {\scriptsize $-26.3\%$} & {\scriptsize $-1.5\%$} & {\scriptsize $-1.2\%$} & {\scriptsize $+0.08$} & {\scriptsize $-35.0\%$} \\
      \midrule
      {MegaSaM} & Raw & 0.1448 & 0.2015 & 83.69 & 0.05147 & 0.0724 & 0.1002 & 94.52 & 0.01577 \\
       & + NVDS & 0.1605 & 0.2200 & 81.40 & 0.05328 & 0.1274 & 0.1733 & 86.12 & 0.02049 \\
      & {\scriptsize $\Delta$} & {\scriptsize $+10.9\%$} & {\scriptsize $+9.2\%$} & {\scriptsize $-2.29$} & {\scriptsize $+3.5\%$} & {\scriptsize $+76.0\%$} & {\scriptsize $+72.8\%$} & {\scriptsize $-8.40$} & {\scriptsize $+29.9\%$} \\
       & + IPS & \textbf{0.1416} & \textbf{0.1986} & \textbf{84.08} & \textbf{0.03683} & \textbf{0.0709} & \textbf{0.0980} & \textbf{94.77} & \textbf{0.01238} \\
       & {\scriptsize $\Delta$} & {\scriptsize $-2.2\%$} & {\scriptsize $-1.4\%$} & {\scriptsize $+0.39$} & {\scriptsize $-28.4\%$} & {\scriptsize $-2.1\%$} & {\scriptsize $-2.2\%$} & {\scriptsize $+0.24$} & {\scriptsize $-21.5\%$} \\
      \bottomrule
    \end{tabular}
\end{table*}

\begin{figure}[th]
  \centering
   \includegraphics[width=0.93\linewidth]{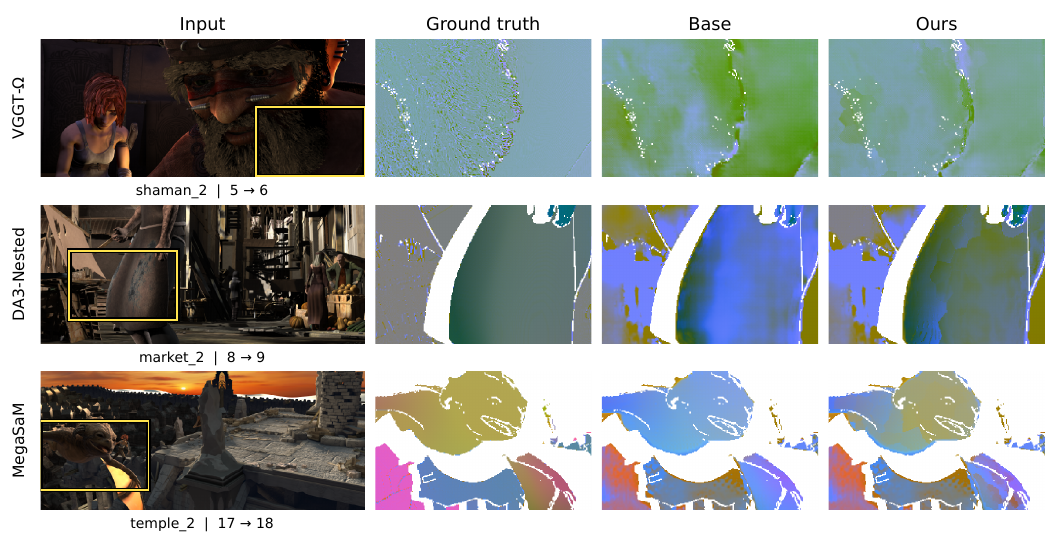}

   \caption{We show clear visual improvements in scene flow quality, encoding signed $xyz$ to RGB, on the MPI-Sintel dataset on each of the base models (top to bottom: VGGT-$\Omega$~\citep{wang2026vggtomega}, DA3~\citep{depthanything3} and MegaSaM~\citep{li2025megasam}) in our benchmarks (\cref{subsec:benchmarks}), indicating the scene moves in 3D closer to the ground truth.}
   \label{fig:sceneflow}
\end{figure}

\begin{figure}[th]
  \centering
   \includegraphics[width=0.93\linewidth]{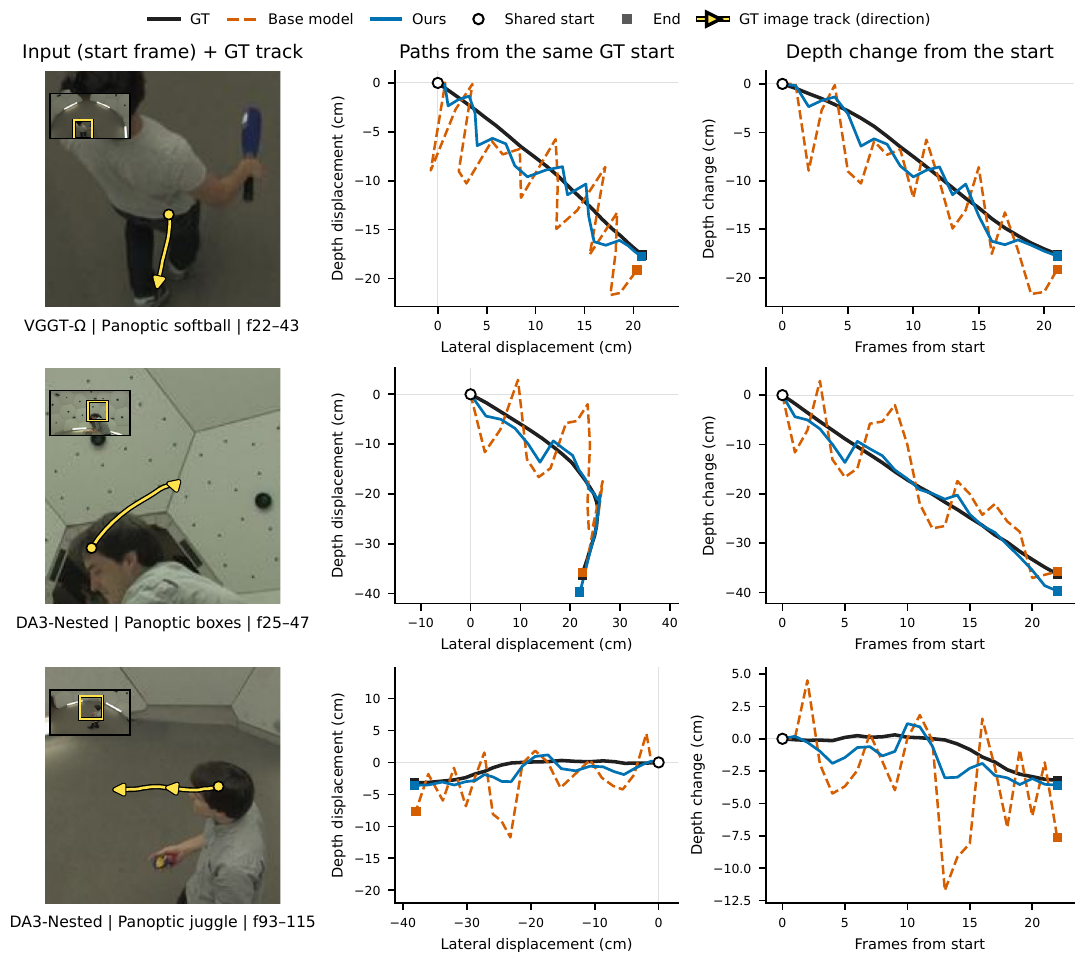}

   \caption{We compare 3D trajectories of selected tracked points from the Panoptic Studio dataset~\citep{joo2015panoptic} in WorldTrack~\citep{feng2025st4rtrack} with the base model (top is VGGT-$\Omega$~\citep{wang2026vggtomega}, middle and bottom are DA3~\citep{depthanything3})'s estimate and our corrected predictions. Depth is aligned such that all depth estimates start the tracking from the same 3D point, thus only judging the shape of the motion. In all 3 cases, our trajectories (blue) are clearly closer to the ground truth (black) than the baseline (dashed orange).}
   \label{fig:trajectory}
\end{figure}

\subsection{Ablation Study}
\label{sec:ablations}
\Cref{tab:ablations} removes or replaces one component at a time on Sintel; per-model results are in \cref{tab:ablations_per_model}.

Motion averaging is essential. Replacing \crefrange{subsec:rotation_averaging}{subsec:pose_smoothing} by using the relative SQPnP motions makes the depth worse than the raw prediction on every metric. Removing one step at a time also costs much of the gain. Chaining the relative rotations instead of rotation averaging (\cref{subsec:rotation_averaging}) loses 40\% of the gap-1 gain, and skipping the positioning solve (\cref{subsec:positioning}) loses 28\%. Replacing positioning by averaging the pairwise translations is worse than the raw prediction on every metric. Removing motion grouping or pose smoothing also costs a large part of the consistency gain, and linked positioning adds a small gain on every metric. Pose smoothing and the median both act over a short window of neighboring frames, so they remove errors that jump between frames more completely than errors that change slowly. This is why the full method improves consistency more between consecutive frames than between frames four apart, 26\% versus 16\%. Without motion selection, the average is slightly more consistent, but individual clips fail and the logRMSE gain vanishes (\cref{supp:gate}).
\begin{table}
    \caption{Ablation on Sintel (22 clips). Each entry is the change relative to the raw prediction, averaged over VGGT-$\Omega$, DA3-Nested and MegaSaM (\%; $\delta_{1.25}$ in percentage points).}
    \label{tab:ablations}
    \centering
    \footnotesize
    \setlength{\tabcolsep}{2.5pt}
    \begin{tabular}{@{}lrrrrr@{}}
      \toprule
       & \multicolumn{3}{c}{Accuracy} & \multicolumn{2}{c}{mACE} \\
      \cmidrule(lr){2-4}\cmidrule(lr){5-6}
      Variant & AbsRel & logRMSE & $\delta_{1.25}$ & gap 1 & gap 4 \\
      \midrule
      \textbf{Full method} & $-2.3$ & $-0.7$ & $+0.25$ & $-26.0$ & $-15.6$ \\
      \midrule
      w/o motion averaging & $+5.5$ & $+3.6$ & $-0.30$ & $+22.0$ & $+8.3$ \\
      \midrule
      \addlinespace
      \multicolumn{6}{@{}l}{\textit{Pipeline Sections}} \\
      w/o rotation averaging & $-0.8$ & $0.0$ & $+0.06$ & $-15.5$ & $-6.4$ \\
      w/o positioning & $-1.2$ & $-0.2$ & $+0.01$ & $-18.8$ & $-7.1$ \\
      w/o motion grouping & $-1.3$ & $-0.2$ & $+0.04$ & $-20.0$ & $-8.3$ \\
      w/o linked positioning & $-2.0$ & $-0.6$ & $+0.21$ & $-24.9$ & $-14.7$ \\
      translation averaging & $+4.0$ & $+4.1$ & $-0.10$ & $+1.6$ & $+6.3$ \\
      w/o motion selection & $-2.4$ & $0.0$ & $+0.32$ & $-27.6$ & $-17.2$ \\
      w/o smoothing & $-1.9$ & $-0.4$ & $+0.21$ & $-15.5$ & $-12.4$ \\
      \bottomrule
    \end{tabular}
\end{table}
\subsection{Qualitative Analysis}
\label{sec:qualitative}
We show qualitative results on MPI Sintel and on real videos from DAVIS~\citep{Perazzi2016}, which has no ground truth, and from Panoptic Studio~\citep{joo2015panoptic} in WorldTrack~\citep{feng2025st4rtrack}, which has ground-truth 3D tracks. In \cref{fig:teaser}, \methodname brings the points of each moving object from different frames back together for MegaSaM~\citep{li2025megasam} (left) and Depth Anything 3~\citep{depthanything3} (middle and right). \Cref{fig:sceneflow} shows that on Sintel, our scene flow is closer to the ground truth for all three base models. In the examples of \cref{fig:trajectory}, where all trajectories start from the same 3D point, the trajectories lifted with the base depth shake from frame to frame, while ours are smooth and follow the ground truth more closely.

\section{Conclusions and Limitations}
\label{sec:conclusions_limitations}
We presented \methodnameFull (\methodname), a training-free, model-agnostic method that makes the depth of moving content temporally consistent by estimating the motion of small rigid pieces with motion averaging and aggregating the base model's own depth along it. These established tools suffice to make dynamic depth substantially more consistent, suggesting that moving content is under-constrained rather than intrinsically hard. We also used mACE, a unitless measure that compares predicted and ground-truth 3D displacements of points along ground-truth correspondences.

Most of the runtime, 4--5 minutes for a 50-frame clip on two GPUs, is spent on off-the-shelf masks and tracks, which can be replaced by faster models. Since \methodname corrects the base model's own predictions, it removes errors that change over time while preserving accuracy, but does not fix errors shared by all frames. It also relies on the base model's cameras, which recent models provide accurately~\citep{wang2026vggtomega}. Runtimes in other settings and further limitations are in \cref{supp:limitations}. In future work, we plan to use the output of \methodname, which requires no ground truth, as pseudo-labels for training feed-forward models that are consistent on moving content.

\section*{Acknowledgments}
This research is supported by the Israel Science
Foundation through a personal grant (ISF 1425/26) and an equipment grant (ISF 4024/26). Yoni Kasten is a Dr. Natalie Shaffer Faculty Fellow.

{
    \small
    \bibliographystyle{ieeenat_fullname}
    \bibliography{main}
}

\clearpage












\renewcommand{\thesection}{S\arabic{section}}
\renewcommand{\thesubsection}{S\arabic{section}.\arabic{subsection}}
\renewcommand{\theequation}{S\arabic{equation}}
\renewcommand{\thefigure}{S\arabic{figure}}
\renewcommand{\thetable}{S\arabic{table}}
\renewcommand{\theHsection}{S\arabic{section}}
\renewcommand{\theHsubsection}{S\arabic{section}.\arabic{subsection}}
\renewcommand{\theHequation}{S\arabic{equation}}
\renewcommand{\theHtable}{S\arabic{table}}
\renewcommand{\theHfigure}{S\arabic{figure}}

\setcounter{section}{0}
\setcounter{subsection}{0}
\setcounter{equation}{0}
\setcounter{figure}{0}
\setcounter{table}{0}

\maketitlesupplementary

\paragraph{Overview.}
This supplementary follows the order of the experiments. Implementation details of \cref{subsec:init}--\ref{subsec:tmc} are in \cref{supp:impl}, whose subsections follow the main paper's order, and the development protocol, \ie which data was used for which choice, is in \cref{supp:protocol}. \Cref{tab:roadmap} maps each topic of the main paper to the section that covers it.

\begin{table}[t]
    \caption{Where each topic of the main paper is covered in this supplementary.}
    \label{tab:roadmap}
    \centering
    \footnotesize
    \setlength{\tabcolsep}{3pt}
    \begin{tabular}{@{}lp{0.47\linewidth}l@{}}
      \toprule
      Main paper & Topic & Supplementary \\
      \midrule
      \cref{subsec:init} & masks, tracks, boundary repair, pieces & \cref{supp:init,supp:dynamic_mask} \\
      \cref{subsec:rotation_averaging} & rotation averaging, chaining, Kabsch & \cref{supp:rotation_averaging,supp:ablations} \\
      \cref{subsec:positioning} & depth-anchored positioning & \cref{supp:positioning} \\
      \cref{subsec:motion_grouping} & motion grouping & \cref{supp:motion_grouping} \\
      \cref{subsec:linked_positioning} & linked positioning & \cref{supp:linked_positioning} \\
      \cref{subsec:gate} & motion selection & \cref{supp:gate} \\
      \cref{subsec:pose_smoothing} & temporal pose smoothing & \cref{supp:pose_smoothing} \\
      \cref{subsec:tmc} & median correction, rendering alternatives & \cref{supp:tmc} \\
      \cref{sec:eval} & ground-truth dynamic region, other metrics & \cref{supp:dynamic_mask,supp:consistency_metrics} \\
      \cref{subsec:benchmarks} & development and held-out data & \cref{supp:protocol} \\
      \cref{subsec:quantitative} & NVDS setup, simple baselines & \cref{supp:baseline} \\
      \cref{sec:ablations} & per-model and additional ablations & \cref{supp:ablations} \\
      \cref{sec:qualitative} & real-world results & \cref{supp:in_the_wild} \\
      \cref{sec:conclusions_limitations} & runtime and limitations & \cref{supp:limitations} \\
      -- & parameter sensitivity, window length & \cref{supp:sensitivity} \\
      -- & 4D tracking and reconstruction & \cref{supp:4d} \\
      \bottomrule
    \end{tabular}
\end{table}

\section{Baseline Comparisons}
\label{supp:baseline}
\paragraph{Prior work: NVDS.}
Few methods correct the temporal inconsistency of moving content in existing depth maps. Methods that enforce consistency on moving content by optimizing or fine-tuning per video~\citep{zhang2021consistent,som2024} replace the base model's prediction rather than correct it (\cref{supp:4d}). The only method that works as a plug-and-play correction of any base model, with no per-video training and with public code, is the stabilizer of NVDS~\citep{NVDS}, which is why it is the baseline of \cref{tab:quantitative}. Its extension NVDS+~\citep{NVDSPLUS} has no public code. The stabilizer replaces rather than refines its input. On Dynamic Replica, its output reaches an AbsRel of 0.119--0.127 for all three base models, although their inputs range from 0.043 to 0.072. Its own consistency measure, OPW (\cref{eq:opw}), also gets worse than that of its input on our benchmarks (on average from 0.21 to 0.23--0.25 on Sintel and from 0.10--0.12 to 0.15--0.17 on Dynamic Replica), whereas on the authors' demo, which we reproduce, it improves from 0.16 to 0.07.

We use the authors' code, checkpoint and default inference settings, and feed the stabilizer the depth of each base model in place of its default depth predictor, which is its plug-and-play use and matches our training-free setting. Our pipeline reproduces the authors' demo output. The stabilizer works on disparity: as in the authors' script, its input in each frame is the inverse depth normalized by its minimum and maximum to $[0,1]$. Its output is relative disparity with an unknown scale and shift per frame. The authors' evaluation aligns each frame separately. Since aligning each frame to the ground truth would remove flicker, we instead fit a scale and shift per frame to the base model's own disparity. We then evaluate NVDS exactly as every other method, with a single scale and shift per video for accuracy and a single scale per video for consistency.

\paragraph{Simple alternatives.}
Beyond prior work, we test two simple corrections. Both use the same tracks, mask and dense interpolation as IPS (\cref{supp:tmc}), so that only the correction of each track differs. The first adapts a component of prior work designed for static scenes, and the second uses no motion model at all. We report them on VGGT-$\Omega$, the most accurate and most consistent base model (\cref{tab:quantitative}), where a correction has the least headroom and an accuracy loss is most visible, on Sintel and on the held-out Dynamic Replica (\cref{tab:baselines}).

The \emph{RCVD filter} adapts the depth filter of Robust CVD~\citep{kopf2021robust} to our sparse tracks. For every track observation, the tracks in its $3\times3$ pixel neighborhood carry the depth of each frame within $\pm4$ to the target frame with the base model's cameras, and the corrected depth is their mean, weighted by depth similarity as in the released code of Robust CVD. Transferring depth with the cameras assumes a static scene. On the fast motion of Sintel, the transferred depths disagree with the target depth, and the filter is worse than the raw prediction, in accuracy (AbsRel $+8.3\%$) and in consistency, most at gap 4 ($+22.8\%$). \cref{fig:motion_projection} shows this failure visually on an in-the-wild DAVIS video.

\begin{figure}
  \centering
  \includegraphics[width=0.95\linewidth]{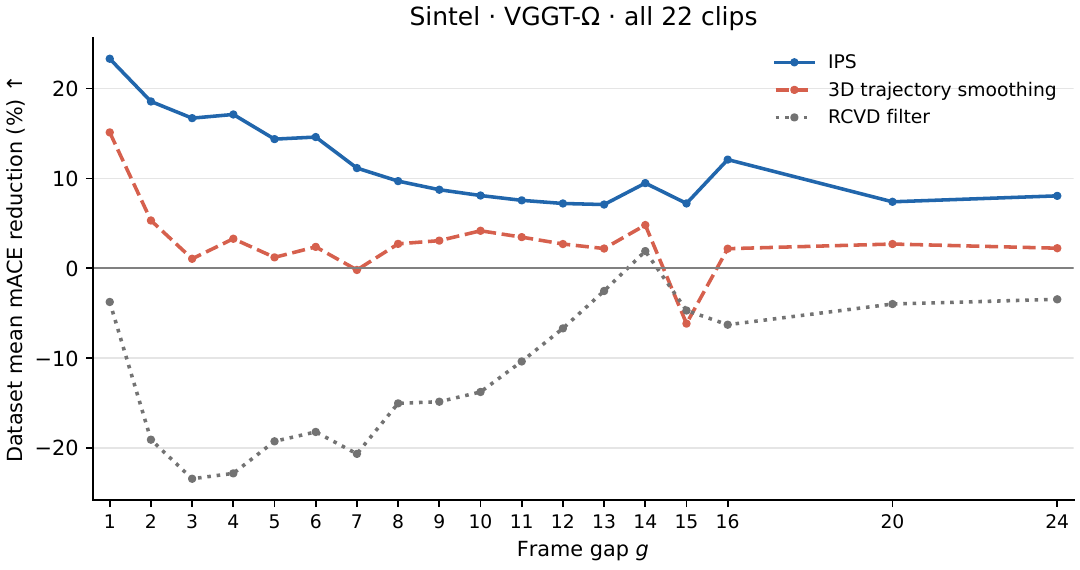}
  \caption{Change of mACE relative to the raw prediction as a function of the frame gap, on the predictions of VGGT-$\Omega$~\citep{wang2026vggtomega} on Sintel. IPS (blue, solid), 3D trajectory smoothing (orange, dashed) and the RCVD filter~\citep{kopf2021robust} (gray, dotted). At each gap, the change is computed over the clips that have ground-truth correspondences at that gap, which excludes a few clips at the largest gaps.}
  \label{fig:baselines_gaps}
\end{figure}

The \emph{3D trajectory smoothing} uses no pieces and no motion. Each track is lifted to world coordinates with the base model's depth and cameras, and a quadratic curve in time is fitted by least squares to its 3D positions over the frames within $\pm h$ (with fewer than four valid samples, the degree is lowered). The value of the curve at the frame, read in camera coordinates, gives the corrected depth of the track. We use $h=5$, selected on the development split by its gap-1 consistency (\cref{supp:sensitivity}), which is also the window of IPS. On Sintel, it improves gap-1 consistency over the raw prediction ($-15.1\%$), but less than IPS ($-23.3\%$), and we reject it for two reasons. First, it degrades accuracy: AbsRel increases by $2.4\%$, logRMSE by $3.1\%$, and $\delta_{1.25}$ drops by $0.10$ points, whereas IPS improves AbsRel by $3.9\%$. Second, its gain fades with the frame gap (\cref{fig:baselines_gaps}). At gap 4 it keeps $22\%$ of its gap-1 gain, whereas IPS keeps $73\%$. Its losses concentrate on fast clips (market\_5, ambush\_2, temple\_2), where a quadratic in world coordinates cannot follow the motion over $\pm5$ frames, while the motion of each piece carries the depth of distant frames correctly.

On Dynamic Replica, whose objects move $0.07$--$0.53$ times as much as those of Sintel (\cref{supp:protocol}), both filters come closer to IPS. At gap 1 both are slightly ahead of IPS ($-25.0\%$ for the RCVD filter and $-24.8\%$ for 3D trajectory smoothing, against $-22.7\%$), although neither difference is significant (Wilcoxon $p=0.16$ and $0.06$). The differences appear beyond gap 1 and in accuracy. IPS is ahead of both at gap 4 ($-11.2\%$, against $-9.2\%$ and $-8.4\%$) and in AbsRel ($-1.2\%$, against $+0.1\%$ and $-0.6\%$), significantly so against 3D trajectory smoothing (Wilcoxon $p<0.01$ for both), while the RCVD filter leaves the accuracy of the raw prediction essentially unchanged.

The two filters and IPS differ in how far they carry depth. Both filters remove frame-to-frame jitter, which is most of the gap-1 inconsistency when the content moves smoothly relative to the frame rate, as on Dynamic Replica. Neither is designed to carry depth across longer spans: the RCVD filter assumes that moving content stays where the cameras alone place it, and a low-order curve cannot follow a trajectory over many frames. IPS carries depth along the motion of each piece, so on held-out data its gain at larger gaps and in accuracy keeps growing with the window, while that of 3D trajectory smoothing turns into a loss (\cref{supp:sensitivity}). The comparison of windows does not favor IPS: on Sintel, the window of 3D trajectory smoothing was selected on the same development split as that of IPS, the RCVD filter uses the window of its original paper, and no method was tuned on Dynamic Replica.

On VGGT-$\Omega$, the most accurate and consistent of the three base models, IPS is therefore the only correction that improves consistency, AbsRel and logRMSE on both datasets: the RCVD filter fails on the fast motion of Sintel, 3D trajectory smoothing loses accuracy there, and NVDS loses both on both datasets.

\begin{table}
    \caption{Baselines on the predictions of VGGT-$\Omega$, the most accurate and most consistent of the three base models, on Sintel (development set) and Dynamic Replica (held out). Changes are relative to the raw prediction (ratio of clip means; $\delta_{1.25}$ in percentage points). All metrics are computed in the predicted dynamic mask; every method except NVDS changes only this region, along the same tracks. IPS is the only method that improves consistency, AbsRel and logRMSE on both datasets. The RCVD filter assumes a static scene and loses accuracy and consistency on Sintel; 3D trajectory smoothing loses accuracy on Sintel, and IPS is better than it at gap 4 and in AbsRel on both datasets.}
    \label{tab:baselines}
    \centering
    \footnotesize
    \setlength{\tabcolsep}{3pt}
    \begin{tabular}{@{}lrrrrr@{}}
      \toprule
      Method & AbsRel$\downarrow$ & logRMSE$\downarrow$ & $\delta_{1.25}\uparrow$ & $\text{mACE}_1\downarrow$ & $\text{mACE}_4\downarrow$ \\
      \midrule
      \multicolumn{6}{@{}l}{\emph{Sintel (22 clips)}} \\
      Raw & 0.0365 & 0.0705 & \textbf{98.47} & 0.01549 & 0.02369 \\
      NVDS & 0.1104 & 0.1600 & 87.20 & 0.03481 & 0.07521 \\
      {\scriptsize $\Delta$} & {\scriptsize $+202.1\%$} & {\scriptsize $+127.0\%$} & {\scriptsize $-11.27$} & {\scriptsize $+124.7\%$} & {\scriptsize $+217.5\%$} \\
      RCVD filter & 0.0396 & 0.0729 & 98.44 & 0.01608 & 0.02909 \\
      {\scriptsize $\Delta$} & {\scriptsize $+8.3\%$} & {\scriptsize $+3.4\%$} & {\scriptsize $-0.03$} & {\scriptsize $+3.8\%$} & {\scriptsize $+22.8\%$} \\
      3D traj.\ smoothing & 0.0374 & 0.0727 & 98.38 & 0.01315 & 0.02291 \\
      {\scriptsize $\Delta$} & {\scriptsize $+2.4\%$} & {\scriptsize $+3.1\%$} & {\scriptsize $-0.10$} & {\scriptsize $-15.1\%$} & {\scriptsize $-3.3\%$} \\
      \cmidrule(l){1-6}
      IPS & \textbf{0.0351} & \textbf{0.0704} & 98.45 & \textbf{0.01188} & \textbf{0.01963} \\
      {\scriptsize $\Delta$} & {\scriptsize $-3.9\%$} & {\scriptsize $-0.2\%$} & {\scriptsize $-0.03$} & {\scriptsize $-23.3\%$} & {\scriptsize $-17.1\%$} \\
      \midrule
      \multicolumn{6}{@{}l}{\emph{Dynamic Replica (29 clips)}} \\
      Raw & 0.0428 & 0.0659 & 98.13 & 0.01285 & 0.02185 \\
      NVDS & 0.1186 & 0.1634 & 86.76 & 0.02423 & 0.06336 \\
      {\scriptsize $\Delta$} & {\scriptsize $+177.0\%$} & {\scriptsize $+147.9\%$} & {\scriptsize $-11.38$} & {\scriptsize $+88.6\%$} & {\scriptsize $+190.0\%$} \\
      RCVD filter & 0.0428 & 0.0658 & \textbf{98.15} & \textbf{0.00963} & 0.01985 \\
      {\scriptsize $\Delta$} & {\scriptsize $+0.1\%$} & {\scriptsize $-0.3\%$} & {\scriptsize $+0.02$} & {\scriptsize $-25.0\%$} & {\scriptsize $-9.2\%$} \\
      3D traj.\ smoothing & 0.0426 & \textbf{0.0656} & \textbf{98.15} & 0.00966 & 0.02001 \\
      {\scriptsize $\Delta$} & {\scriptsize $-0.6\%$} & {\scriptsize $-0.5\%$} & {\scriptsize $+0.02$} & {\scriptsize $-24.8\%$} & {\scriptsize $-8.4\%$} \\
      \cmidrule(l){1-6}
      IPS & \textbf{0.0423} & 0.0657 & 98.14 & 0.00993 & \textbf{0.01941} \\
      {\scriptsize $\Delta$} & {\scriptsize $-1.2\%$} & {\scriptsize $-0.4\%$} & {\scriptsize $0.00$} & {\scriptsize $-22.7\%$} & {\scriptsize $-11.2\%$} \\
      \bottomrule
    \end{tabular}
\end{table}

\section{Real-World Evaluation}
\label{supp:in_the_wild}
To test whether IPS carries over from synthetic benchmarks to real footage, we evaluate it on the two real subsets of WorldTrack~\citep{feng2025st4rtrack}: Panoptic Studio~\citep{joo2015panoptic}, with people filmed by a static camera, and Aria Digital Twin (ADT), with egocentric videos of a moving camera and hand-held objects. We run all 50 clips of each subset, using the first 128 frames, with no clip selection. Since these sets have ground-truth 3D tracks but no ground-truth depth maps, we measure accuracy and consistency at the ground-truth track points inside our predicted mask, with the same protocols as in the main paper: one median scale and shift per video for accuracy, and one median scale per video for consistency. As before, masks and tracks are estimated at inference, and no ground truth is used.

On ADT, the detection prompts miss most hand-held objects (\cref{supp:dynamic_mask}). 16 of the 50 clips receive no usable mask, so IPS leaves their depth unchanged, and in 13 more too few ground-truth tracks fall inside the mask to evaluate (8 of them have no moving track in view). We report the remaining 21 clips. For MegaSaM~\citep{li2025megasam}, \cref{tab:in_the_wild} uses its in-the-wild camera setting, as in its own demo, on both subsets. Its benchmark setting, which we use on Sintel and Dynamic Replica, skips MegaSaM's checks for poorly observable cameras, and its focal length collapsed on four static-camera Panoptic Studio clips (from about 466 to below 50 pixels). These clips are included in \cref{tab:in_the_wild}, where the in-the-wild setting gives them focal lengths of 408--442 pixels. IPS keeps the base cameras, so such clips measure the camera failure rather than IPS.

\Cref{tab:in_the_wild} shows that IPS improves the consistency of every base model on both subsets, by 27--46\% at gap 1 except for MegaSaM on Panoptic Studio, and improves or preserves accuracy in every setting except MegaSaM on Panoptic Studio, where logRMSE increases by 0.7\%. Gains decrease with the frame gap, as the temporal median correction aggregates only within $\pm5$ frames. A longer window increases the gain at large gaps (\cref{tab:window_wt}): with $h=32$, $\text{mACE}_{16}$ improves for all three base models on ADT and for DA3-Nested and MegaSaM on Panoptic Studio, as on Dynamic Replica. On Panoptic Studio, it also reduces the gap-1 gain of VGGT-$\Omega$ and MegaSaM and the accuracy of VGGT-$\Omega$, the trade-off discussed in \cref{supp:sensitivity}.

\begin{figure*}
  \centering
  \includegraphics[width=\linewidth]{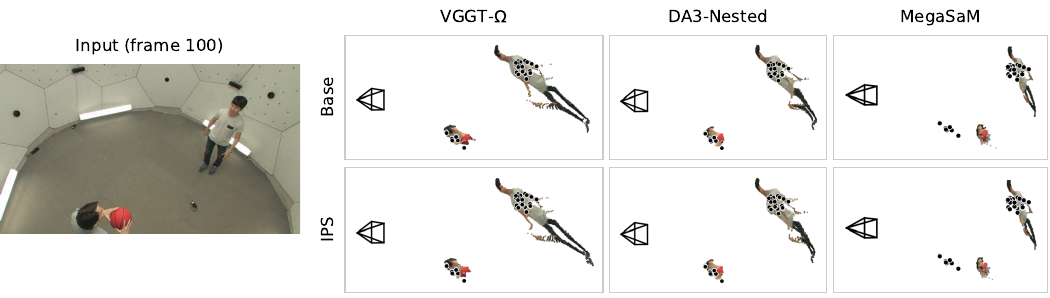}
  \caption{Frame 100 of Panoptic Studio basketball\_6, seen from the side, with the camera on the left and depth increasing to the right. Base predictions (top) and IPS (bottom). Black dots are the ground-truth 3D track points, placed on each model's rays with a single median scale per video, as in the consistency metric. Each column is shown in the units of its own model. VGGT-$\Omega$ and DA3-Nested place both players on their tracks. MegaSaM places the player close to the camera (bottom of the input frame) about $40\%$ too far relative to the player at the back. The error is shared by all frames, so IPS leaves it unchanged.}
  \label{fig:basketball6}
\end{figure*}

MegaSaM on Panoptic Studio is the most consistent prediction we evaluate (raw $\text{mACE}_1$ of $0.0040$, against $0.0054$ for VGGT-$\Omega$ and $0.0099$ for DA3-Nested), which leaves IPS the least headroom ($-10.1\%$ at gap 1). Its small accuracy loss comes from a single clip, basketball\_6. Without it, the change goes from AbsRel $+0.0\%$, logRMSE $+0.7\%$ and $\delta_{1.25}$ $-0.05$ points to $-0.7\%$, $-0.7\%$ and $+0.01$ points. In this clip, MegaSaM compresses the depth range of the moving content: the player close to the camera (1.7--2.6\,m) is placed about $40\%$ too far relative to the player at the back, in every frame in which both are visible (\cref{fig:basketball6}).
The per-video alignment compensates with an extreme fit (scale $2.50$, shift $-5.22$\,m, in a scene whose tracked points lie $3.5$\,m from the camera on average). IPS changes the depth of this clip by a median of only $0.13\%$, but the re-fitted alignment moves (scale $2.6$, shift $-5.58$\,m), and logRMSE rises from $0.1329$ to $0.1614$ ($+21\%$). Scoring IPS with the alignment of the raw prediction isolates the effect of the depth change: logRMSE then changes by $+0.2\%$ on this clip and by $-0.9\%$ over all 50 clips, improving on 39 of them. IPS cannot remove a depth error that is shared by all frames (\cref{supp:limitations}).

\begin{table*}
    \caption{Accuracy and temporal consistency on the real-world subsets of WorldTrack, at the ground-truth track points inside the predicted dynamic mask. Each model is compared to its own raw prediction; $\Delta$ is the relative change (ratio of clip means, \%; $\delta_{1.25}$ in percentage points). On ADT, 21 of 50 clips have a mask and enough ground-truth tracks inside it to be evaluated. The small accuracy loss of MegaSaM on Panoptic Studio comes from a single clip (\cref{supp:in_the_wild}).}
    \label{tab:in_the_wild}
    \centering
    \small
    \setlength{\tabcolsep}{4pt}
    \begin{tabular}{@{}llrrrrrrrrrr@{}}
      \toprule
       & & \multicolumn{5}{c}{Panoptic Studio (50 clips)} & \multicolumn{5}{c}{ADT (21 clips)} \\
      \cmidrule(lr){3-7}\cmidrule(l){8-12}
      Model & & AbsRel$\downarrow$ & logRMSE$\downarrow$ & $\delta_{1.25}\uparrow$ & $\text{mACE}_1\downarrow$ & $\text{mACE}_4\downarrow$ & AbsRel$\downarrow$ & logRMSE$\downarrow$ & $\delta_{1.25}\uparrow$ & $\text{mACE}_1\downarrow$ & $\text{mACE}_4\downarrow$ \\
      \midrule
      VGGT-$\Omega$ & Raw & 0.0190 & 0.0262 & \textbf{99.99} & 0.00542 & 0.00930 & 0.0586 & 0.1171 & 93.83 & 0.02673 & 0.05671 \\
       & + IPS & \textbf{0.0187} & \textbf{0.0256} & \textbf{99.99} & \textbf{0.00382} & \textbf{0.00868} & \textbf{0.0579} & \textbf{0.1155} & \textbf{93.87} & \textbf{0.01693} & \textbf{0.04945} \\
       & {\scriptsize $\Delta$} & {\scriptsize $-1.6\%$} & {\scriptsize $-2.1\%$} & {\scriptsize $+0.00$} & {\scriptsize $-29.5\%$} & {\scriptsize $-6.7\%$} & {\scriptsize $-1.1\%$} & {\scriptsize $-1.3\%$} & {\scriptsize $+0.04$} & {\scriptsize $-36.7\%$} & {\scriptsize $-12.8\%$} \\
      \midrule
      DA3-Nested & Raw & 0.0243 & 0.0338 & 99.74 & 0.00986 & 0.01563 & 0.0588 & 0.2064 & 94.09 & 0.01963 & 0.03665 \\
       & + IPS & \textbf{0.0233} & \textbf{0.0323} & \textbf{99.77} & \textbf{0.00531} & \textbf{0.01265} & \textbf{0.0576} & \textbf{0.2055} & \textbf{94.39} & \textbf{0.01075} & \textbf{0.03036} \\
       & {\scriptsize $\Delta$} & {\scriptsize $-4.2\%$} & {\scriptsize $-4.4\%$} & {\scriptsize $+0.03$} & {\scriptsize $-46.1\%$} & {\scriptsize $-19.1\%$} & {\scriptsize $-2.0\%$} & {\scriptsize $-0.4\%$} & {\scriptsize $+0.30$} & {\scriptsize $-45.2\%$} & {\scriptsize $-17.2\%$} \\
      \midrule
      MegaSaM & Raw & \textbf{0.0282} & \textbf{0.0420} & \textbf{98.73} & 0.00399 & \textbf{0.00973} & 0.0608 & 0.1464 & 94.88 & 0.01588 & 0.04325 \\
       & + IPS & \textbf{0.0282} & 0.0423 & 98.68 & \textbf{0.00359} & 0.00975 & \textbf{0.0596} & \textbf{0.1419} & \textbf{95.15} & \textbf{0.01165} & \textbf{0.03827} \\
       & {\scriptsize $\Delta$} & {\scriptsize $+0.0\%$} & {\scriptsize $+0.7\%$} & {\scriptsize $-0.05$} & {\scriptsize $-10.1\%$} & {\scriptsize $+0.3\%$} & {\scriptsize $-1.8\%$} & {\scriptsize $-3.0\%$} & {\scriptsize $+0.27$} & {\scriptsize $-26.6\%$} & {\scriptsize $-11.5\%$} \\
      \bottomrule
    \end{tabular}
\end{table*}

\section{Sensitivity}
\label{supp:sensitivity}
\paragraph{Parameter sensitivity.}
We test how sensitive IPS is to its parameters on Dynamic Replica, which took no part in development (\cref{supp:protocol}). We change one parameter at a time, by $\pm50\%$ or by halving and doubling, and keep all others at their values (\cref{tab:sensitivity}). The parameters cover piece decomposition (piece area), motion grouping (group cap and compatibility threshold), linking (link tolerances), motion selection (reprojection gate), pose smoothing ($\sigma_t$ and the projection tolerance $\tau$) and the temporal median correction (depth similarity $\sigma_r$ and fade radius). The window $h$ is analyzed separately below.

Seven of the nine parameters change the gap-1 consistency gain by at most $0.9$ points and the logRMSE gain by at most $0.11$ points. On Dynamic Replica, $\tau$ and the fade radius change the results by less than $0.1$ points. They do act on Sintel, where $\tau=1.5$ reduces the gap-1 gain from $26.0\%$ to $24.2\%$. The two exceptions, $\sigma_t$ and the gate, set how far IPS departs from the motion of each piece and frame. Making them stricter costs both consistency and accuracy, and making them looser improves both ($\sigma_t=2.25$: $-28.2\%$ $\text{mACE}_1$, $-1.43\%$ logRMSE; gate $\times1.5$: $-27.2\%$, $-1.44\%$). The values chosen on Sintel are therefore conservative on held-out data rather than tuned to it. We keep the gate at its value since it guards against rare failures that the averages hide (\cref{supp:gate}).

\begin{table}
    \caption{Parameter sensitivity of IPS on Dynamic Replica (29 clips), averaged over the three base models. Each cell is the change relative to the raw prediction (\%, lower is better) when one parameter is set to its lower or higher value, all others at their chosen values (bold); the first row is IPS with the chosen values. The gate factor scales all three thresholds of the reprojection test (\cref{supp:gate}), and the link factor scales both link tolerances (\cref{supp:linked_positioning}). $\tau$, piece area and fade radius in pixels.}
    \label{tab:sensitivity}
    \centering
    \footnotesize
    \setlength{\tabcolsep}{3pt}
    \begin{tabular}{@{}llrrrr@{}}
      \toprule
      & & \multicolumn{2}{c}{$\text{mACE}_1$} & \multicolumn{2}{c}{logRMSE} \\
      \cmidrule(lr){3-4}\cmidrule(l){5-6}
      Parameter & Values & low & high & low & high \\
      \midrule
      IPS (bold values) & & \multicolumn{2}{c}{$-26.4$} & \multicolumn{2}{c}{$-1.28$} \\
      \midrule
      Smoothing $\sigma_t$ & 0.75/\textbf{1.5}/2.25 & $-20.8$ & $-28.2$ & $-1.05$ & $-1.43$ \\
      Tolerance $\tau$ & 1.5/\textbf{3}/6 & $-26.3$ & $-26.4$ & $-1.28$ & $-1.28$ \\
      Gate & $\times$0.5/\textbf{1}/1.5 & $-24.2$ & $-27.2$ & $-0.78$ & $-1.44$ \\
      Group cap & 16/\textbf{32}/48 & $-26.8$ & $-26.2$ & $-1.21$ & $-1.27$ \\
      Group thresh. & .015/\textbf{.03}/.045 & $-26.7$ & $-25.8$ & $-1.32$ & $-1.17$ \\
      Link tol. & $\times$0.5/\textbf{1}/1.5 & $-26.4$ & $-26.1$ & $-1.23$ & $-1.25$ \\
      Piece area & 165/\textbf{330}/495 & $-27.3$ & $-25.9$ & $-1.25$ & $-1.27$ \\
      TMC $\sigma_r$ & .01/\textbf{.02}/.04 & $-26.2$ & $-26.4$ & $-1.27$ & $-1.28$ \\
      Fade radius & 4/\textbf{8}/16 & $-26.4$ & $-26.4$ & $-1.28$ & $-1.28$ \\
      \bottomrule
    \end{tabular}
\end{table}

\begin{figure*}
  \centering
   \includegraphics[width=\linewidth]{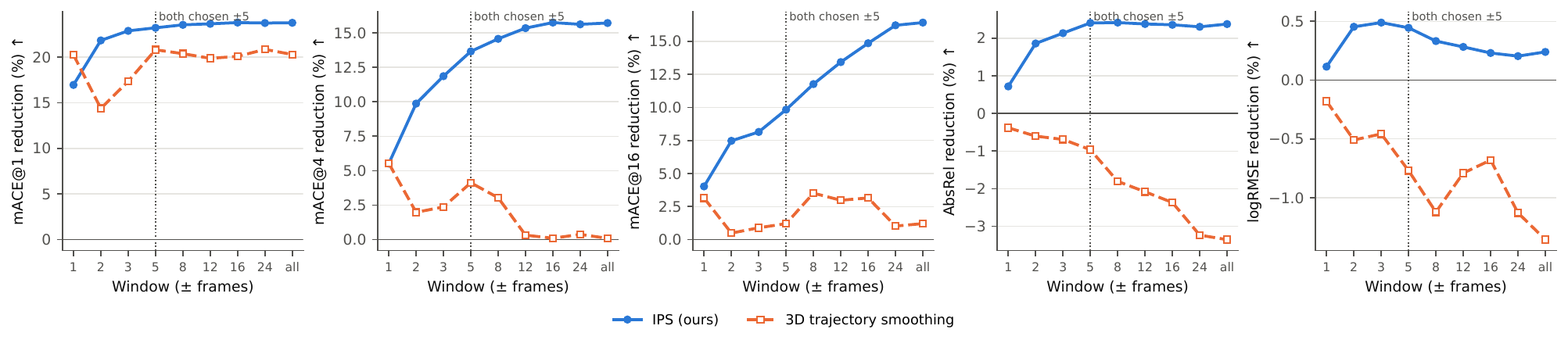}
   \caption{Effect of the window length on the Sintel development split (10 clips, 3-model mean). Each panel shows the reduction relative to the raw prediction (\%, higher is better) as a function of the window $\pm h$. From left to right: $\text{mACE}$ at gaps 1, 4 and 16, AbsRel and logRMSE. IPS (blue, solid) and 3D trajectory smoothing (orange, dashed); both use $h=5$.}
   \label{fig:window_dev}
\end{figure*}

\paragraph{Window length.}
The window of the temporal median correction was set to $h=5$ early in development. The decision rule on the development split (\cref{supp:impl}) then tested whether a longer window ($h=8$, $12$, $16$, $24$ or the whole clip) should replace it, and every longer window failed because it increases the AbsRel and logRMSE of VGGT-$\Omega$. \Cref{fig:window_dev} shows the development curves. The gap-1 gain levels off from $h=3$, the gains at gaps 4 and 16 keep growing with the window, and the logRMSE gain peaks at $h=3$ and then declines slowly. The 3D trajectory smoothing of \cref{supp:baseline} received its own selection on the same split: the window with the best gap-1 consistency among $h\in\{2,3,5,8,12\}$, with no accuracy constraint, which is $h=5$, the same as IPS. On the development split it is less accurate than the raw prediction at every window.

\begin{figure*}
  \centering
   \includegraphics[width=\linewidth]{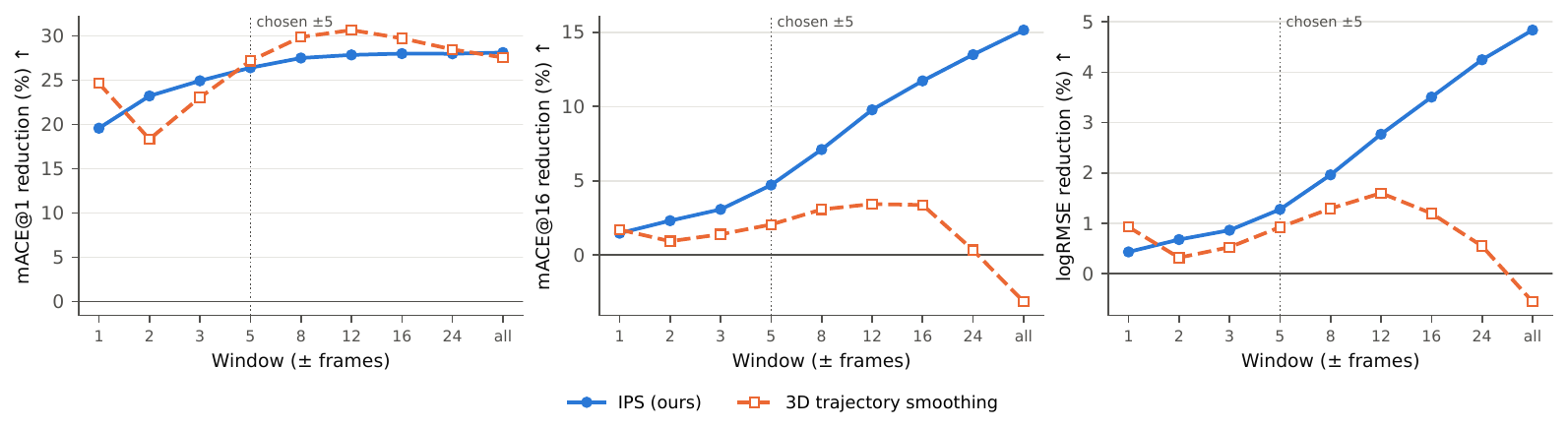}
   \caption{Effect of the window length on Dynamic Replica (29 clips, 3-model mean), which took no part in development. Each panel shows the reduction relative to the raw prediction (\%, higher is better) as a function of the window $\pm h$. From left to right: $\text{mACE}$ at gaps 1 and 16, and logRMSE. IPS (blue, solid) and 3D trajectory smoothing (orange, dashed).}
   \label{fig:window_heldout}
\end{figure*}

On Dynamic Replica, which took no part in either choice (\cref{fig:window_heldout}), the two methods behave differently as the window grows. For IPS, the gap-1 gain levels off ($-26.4\%$ at $h=5$, $-28.1\%$ for the whole clip), while the gain at gap 16 and the accuracy gain keep growing up to the whole clip ($\text{mACE}_{16}$ from $-4.7\%$ to $-15.2\%$, logRMSE from $-1.3\%$ to $-4.8\%$), for all three base models: the motion of each piece carries the depth of distant frames correctly. 3D trajectory smoothing is ahead of IPS at gap 1 for $h\geq5$ (up to $-30.7\%$ at $h=12$), but its gain at gap 16 stays below $3.5\%$ and turns into a loss for the whole clip ($+3.1\%$), and so does its accuracy gain, since a quadratic cannot follow a trajectory over many frames. At $h=1$, the fit through three samples is a line, which reduces to a three-frame average. This explains the dip at $h=2$, the first window with a quadratic.

The window therefore sets a trade-off between consistency at large gaps and accuracy. In almost every setting we measured, a longer window improves consistency at large gaps, since the median combines the depth of more distant frames: on Sintel, Dynamic Replica and ADT for all three base models (\cref{tab:window_wt}), and on Panoptic Studio for DA3-Nested and MegaSaM. Its effect on accuracy depends on the base model. It improves the accuracy of all three base models on Dynamic Replica and, on average, on ADT, but reduces that of VGGT-$\Omega$, the most accurate base model, on Sintel, where its logRMSE increases by $0.5$ points from $h=5$ to $h=24$ on the development split, and on Panoptic Studio, where its logRMSE gain shrinks from $-2.1\%$ at $h=5$ to $-0.1\%$ at $h=32$. We keep $h=5$, as chosen by the decision rule. When consistency over long spans matters more than accuracy, a longer window is a valid setting for IPS, unlike for 3D trajectory smoothing, which loses both large-gap consistency and accuracy as its window grows.

\begin{table}
    \caption{Effect of the window $h$ of the temporal median correction on the 128-frame real-world clips of WorldTrack ($h=5$ is the setting of all other results; the $h=5$ rows are the runs of \cref{tab:in_the_wild}). Each entry is the change relative to the raw prediction of the same model (ratio of clip means, \%). Only $h$ changes.}
    \label{tab:window_wt}
    \centering
    \footnotesize
    \setlength{\tabcolsep}{4pt}
    \begin{tabular}{@{}llrrrr@{}}
      \toprule
       & $h$ & $\text{mACE}_1$ & $\text{mACE}_{16}$ & AbsRel & logRMSE \\
      \midrule
      \multicolumn{6}{@{}l}{\emph{Panoptic Studio (50 clips)}} \\
      VGGT-$\Omega$ & 5 & $-29.5$ & $-2.7$ & $-1.6$ & $-2.1$ \\
       & 16 & $-28.0$ & $-2.7$ & $-1.6$ & $-1.6$ \\
       & 32 & $-25.9$ & $+0.9$ & $-0.6$ & $-0.1$ \\
      \addlinespace
      DA3-Nested & 5 & $-46.1$ & $-7.3$ & $-4.2$ & $-4.4$ \\
       & 16 & $-47.0$ & $-11.9$ & $-6.0$ & $-5.2$ \\
       & 32 & $-46.2$ & $-10.8$ & $-6.3$ & $-5.0$ \\
      \addlinespace
      MegaSaM & 5 & $-10.1$ & $-0.9$ & $+0.0$ & $+0.7$ \\
       & 16 & $-8.2$ & $-4.1$ & $-1.8$ & $-1.9$ \\
       & 32 & $-6.8$ & $-8.2$ & $-4.2$ & $-5.5$ \\
      \midrule
      \multicolumn{6}{@{}l}{\emph{ADT (21 clips)}} \\
      VGGT-$\Omega$ & 5 & $-36.7$ & $-0.4$ & $-1.1$ & $-1.3$ \\
       & 16 & $-39.0$ & $-3.0$ & $-1.9$ & $-1.8$ \\
       & 32 & $-39.0$ & $-4.6$ & $-3.9$ & $-5.1$ \\
      \addlinespace
      DA3-Nested & 5 & $-45.2$ & $-4.3$ & $-2.0$ & $-0.4$ \\
       & 16 & $-48.3$ & $-10.0$ & $-3.0$ & $-1.8$ \\
       & 32 & $-48.4$ & $-12.5$ & $-3.6$ & $-2.7$ \\
      \addlinespace
      MegaSaM & 5 & $-26.6$ & $-3.5$ & $-1.8$ & $-3.0$ \\
       & 16 & $-29.5$ & $-9.5$ & $-3.7$ & $-3.8$ \\
       & 32 & $-29.5$ & $-11.6$ & $-3.8$ & $-4.3$ \\
      \bottomrule
    \end{tabular}
\end{table}

\section{Dynamic Mask}
\label{supp:dynamic_mask}
\paragraph{Mask quality.}
IPS takes a mask of the moving content as an input, like the depth and cameras of the base model; the mask only decides where IPS corrects. For our experiments we compute it automatically, with detection prompts written for the content of Sintel (\cref{supp:init}). With the ground-truth mask instead, the gains are similar (\cref{tab:eval_gt_mask}), so they do not come from our mask, and other sources of a motion mask, such as the motion probability that MegaSaM predicts, could replace it. \cref{tab:dynamic_mask_coverage} reports the intersection-over-union, recall and precision of our mask. It is good on Sintel and Dynamic Replica, where the prompts cover most of the moving content, and fails on several DAVIS clips.

\begin{table}
    \caption{Quality of the predicted dynamic mask against the ground-truth dynamic region on Sintel (22 clips; moving pixels), Dynamic Replica (29 clips; moving objects) and DAVIS (50 clips, first 50 frames; annotated objects). Mean over clips. A clip without a mask counts as IoU and recall of zero.}
    \label{tab:dynamic_mask_coverage}
    \centering
    \small
    \begin{tabular}{@{}lrrr@{}}
      \toprule
      Dataset & IoU$\uparrow$ & Recall$\uparrow$ & Precision$\uparrow$ \\
      \midrule
      Sintel & 0.64 & 0.71 & 0.84 \\
      Dynamic Replica & 0.79 & 0.85 & 0.92 \\
      DAVIS & 0.62 & 0.71 & 0.79 \\
      \bottomrule
    \end{tabular}
\end{table}

\paragraph{Failures.}
On Sintel, the mask of ambush\_7 covers 98\% of the frame while the ground-truth dynamic region covers 23\% (IoU 0.22). The mask of sleeping\_2, a nearly static scene, lies entirely on static content (IoU 0). On Dynamic Replica, the mask of 146e05 misses a moving sheep and includes a large part of a wall (IoU 0.52). On DAVIS, the prompts do not cover cars, so car-turn receives no mask and the drift clips score an IoU of zero. Some low DAVIS scores are partly due to the annotation, which marks only the main object: in dance-jump and breakdance, people in the background move but are not annotated, and our mask also includes parts of a static statue in dance-jump.

On the real-world subsets of WorldTrack, which have no ground-truth segmentation, we measure the share of moving ground-truth tracks that fall inside the mask. On Panoptic Studio, every clip has a mask, and it contains on average 87\% of the moving tracks, with no clip below 10\%. On ADT, the prompts miss most hand-held objects. 16 of the 50 clips receive no mask, 8 more have no moving track in view, and in the remaining 26 the mask contains on average 32\% of the moving tracks (median 10\%, 13 clips below 10\%). This is why only 21 ADT clips can be evaluated in \cref{supp:in_the_wild}. Since IPS leaves the depth unchanged outside the mask, a missed object keeps its raw depth. A larger prompt set, or the motion estimates that some base models already produce, could replace our masks.

\paragraph{Coverage and effect of mask errors.}
On Sintel, the mask contains 71\% of the ground-truth dynamic pixels, and IPS changes the depth of 56--62\% of them, depending on the base model. On Dynamic Replica, these numbers are 85\% and 70--78\%. The rest lies outside the mask, or has no selected motion or nearby track, and keeps its raw depth. The consistency gain of a clip does not correlate significantly with the IoU, recall or precision of its mask for any model on either dataset (Spearman $p>0.05$). On static content that the mask includes by mistake, IPS still reduces $\text{mACE}_1$ on average. On Dynamic Replica, where this content is true background, AbsRel increases there (median $+0.2\%$ to $+3.7\%$, depending on the model), since the motion of a piece wrongly includes background points.

\paragraph{Ground-truth masks.}
To separate the effect of the mask from that of IPS, we run IPS on the synthetic sets twice: once with our mask and once with the ground-truth dynamic mask, and evaluate both inside the ground-truth dynamic region (\cref{tab:eval_gt_mask}). Both runs use the same pipeline and freshly computed tracks, so the predicted-mask rows differ slightly from \cref{tab:quantitative}. Both masks give similar results. The ground-truth mask is more consistent for DA3-Nested and MegaSaM on Sintel and for VGGT-$\Omega$ on Dynamic Replica. For VGGT-$\Omega$ on Sintel, it is more consistent on 18 of 22 clips, but less consistent on average ($-18.2\%$ against $-22.7\%$), because a single clip, temple\_2, holds a third of the raw error and gains less with the ground-truth mask. The slight accuracy loss of VGGT-$\Omega$ on Sintel with either mask is also due to single clips: cave\_4 dominates logRMSE and bamboo\_1 dominates $\delta_{1.25}$. The median logRMSE change is $-0.5\%$ with our mask and $-0.9\%$ with the ground-truth mask, and the median $\delta_{1.25}$ changes by at most $0.01$ points with either mask.

\begin{table*}
    \caption{IPS with the predicted or the ground-truth dynamic mask, evaluated inside the ground-truth dynamic region of Sintel (22 clips) and Dynamic Replica (29 clips). ``Predicted'': IPS on our mask; ``GT'': IPS on the ground-truth mask. Both runs use the same pipeline with freshly computed tracks. Changes are relative to the raw prediction ($\delta_{1.25}$ in percentage points); mACE at gap 1.}
    \label{tab:eval_gt_mask}
    \centering
    \small
    \begin{tabular}{@{}llrrrrrrrr@{}}
      \toprule
       & & \multicolumn{4}{c}{Sintel} & \multicolumn{4}{c}{Dynamic Replica} \\
      \cmidrule(lr){3-6}\cmidrule(lr){7-10}
      Model & & AbsRel$\downarrow$ & logRMSE$\downarrow$ & $\delta_{1.25}\uparrow$ & mACE$\downarrow$ & AbsRel$\downarrow$ & logRMSE$\downarrow$ & $\delta_{1.25}\uparrow$ & mACE$\downarrow$ \\
      \midrule
      {VGGT-$\Omega$} & Raw & 0.0419 & 0.0705 & 97.84 & 0.02474 & 0.0417 & 0.0637 & 97.95 & 0.01446 \\
      & Predicted & 0.0409 & 0.0705 & 97.70 & 0.01913 & 0.0411 & 0.0634 & 97.96 & 0.01158 \\
      & {\scriptsize $\Delta$} & {\scriptsize $-2.6\%$} & {\scriptsize $-0.0\%$} & {\scriptsize $-0.14$} & {\scriptsize $-22.7\%$} & {\scriptsize $-1.4\%$} & {\scriptsize $-0.5\%$} & {\scriptsize $+0.01$} & {\scriptsize $-19.9\%$} \\
       & GT & 0.0413 & 0.0706 & 97.73 & 0.02025 & 0.0411 & 0.0632 & 97.95 & 0.01122 \\
       & {\scriptsize $\Delta$} & {\scriptsize $-1.5\%$} & {\scriptsize $+0.1\%$} & {\scriptsize $-0.11$} & {\scriptsize $-18.2\%$} & {\scriptsize $-1.4\%$} & {\scriptsize $-0.8\%$} & {\scriptsize $-0.00$} & {\scriptsize $-22.4\%$} \\
      \midrule
      {DA3-Nested} & Raw & 0.1436 & 0.1944 & 85.25 & 0.03791 & 0.0679 & 0.0928 & 95.32 & 0.02397 \\
       & Predicted & 0.1427 & 0.1937 & 85.43 & 0.02991 & 0.0667 & 0.0916 & 95.39 & 0.01776 \\
        & {\scriptsize $\Delta$} & {\scriptsize $-0.6\%$} & {\scriptsize $-0.3\%$} & {\scriptsize $+0.19$} & {\scriptsize $-21.1\%$} & {\scriptsize $-1.8\%$} & {\scriptsize $-1.4\%$} & {\scriptsize $+0.07$} & {\scriptsize $-25.9\%$} \\
       & GT & 0.1422 & 0.1931 & 85.48 & 0.02835 & 0.0668 & 0.0914 & 95.44 & 0.01780 \\
       & {\scriptsize $\Delta$} & {\scriptsize $-1.0\%$} & {\scriptsize $-0.7\%$} & {\scriptsize $+0.23$} & {\scriptsize $-25.2\%$} & {\scriptsize $-1.7\%$} & {\scriptsize $-1.5\%$} & {\scriptsize $+0.12$} & {\scriptsize $-25.8\%$} \\
      \midrule
      {MegaSaM} & Raw & 0.1609 & 0.2196 & 80.90 & 0.05569 & 0.0669 & 0.0934 & 95.85 & 0.01722 \\
       & Predicted & 0.1579 & 0.2165 & 81.32 & 0.04250 & 0.0655 & 0.0915 & 95.93 & 0.01391 \\
      & {\scriptsize $\Delta$} & {\scriptsize $-1.8\%$} & {\scriptsize $-1.4\%$} & {\scriptsize $+0.42$} & {\scriptsize $-23.7\%$} & {\scriptsize $-2.1\%$} & {\scriptsize $-2.0\%$} & {\scriptsize $+0.08$} & {\scriptsize $-19.2\%$} \\
       & GT & 0.1580 & 0.2162 & 81.31 & 0.04060 & 0.0653 & 0.0913 & 96.01 & 0.01357 \\
       & {\scriptsize $\Delta$} & {\scriptsize $-1.8\%$} & {\scriptsize $-1.6\%$} & {\scriptsize $+0.41$} & {\scriptsize $-27.1\%$} & {\scriptsize $-2.4\%$} & {\scriptsize $-2.3\%$} & {\scriptsize $+0.16$} & {\scriptsize $-21.2\%$} \\
      \bottomrule
    \end{tabular}
\end{table*}

\section{Other Consistency Metrics}
\label{supp:consistency_metrics}
Several temporal consistency metrics have been proposed (\cref{sec:eval}). Each was designed for a different setting, and none compares the motion of moving content with the ground truth along true correspondences. We review their definitions, explain how they differ from mACE on moving content, and evaluate IPS under each of them (\cref{tab:consistency_metrics}). IPS improves every metric for every base model on both benchmarks.

\begin{table*}
    \caption{IPS under the temporal consistency metrics of prior work at frame gap 1, inside our dynamic mask, on Sintel (22 clips) and Dynamic Replica (29 clips). Each cell is the change of IPS relative to the raw prediction (ratio of clip means, \%, lower is better). TEPE and tracked TEPE are computed in disparity. OPW uses optical flow estimated by GMFlow. TAE and MFC reproject depth with the ground-truth cameras; MFC is our implementation of its camera-based definition, since no evaluation code is released.}
    \label{tab:consistency_metrics}
    \centering
    \small
    \begin{tabular}{@{}lrrrrrrrrrrrr@{}}
      \toprule
       & \multicolumn{6}{c}{Sintel} & \multicolumn{6}{c}{Dynamic Replica} \\
      \cmidrule(lr){2-7}\cmidrule(l){8-13}
      Model & mACE & tr.\ TEPE & TEPE & OPW & TAE & MFC & mACE & tr.\ TEPE & TEPE & OPW & TAE & MFC \\
      \midrule
      VGGT-$\Omega$ & $-23.3$ & $-17.8$ & $-5.4$ & $-2.7$ & $-4.1$ & $-1.4$ & $-22.7$ & $-23.8$ & $-11.5$ & $-10.7$ & $-4.6$ & $-5.0$ \\
      DA3-Nested & $-26.3$ & $-32.0$ & $-12.5$ & $-15.4$ & $-7.7$ & $-11.4$ & $-35.0$ & $-37.7$ & $-23.7$ & $-20.2$ & $-12.1$ & $-12.9$ \\
      MegaSaM & $-28.4$ & $-29.9$ & $-14.0$ & $-19.6$ & $-8.9$ & $-8.5$ & $-21.5$ & $-20.5$ & $-10.9$ & $-13.3$ & $-6.3$ & $-6.1$ \\
      \bottomrule
    \end{tabular}
\end{table*}

\paragraph{TEPE.}
\citet{karaev2023dynamicstereo} measure the Temporal End-Point Error, the change of disparity $\hat{D}$ at each pixel compared to the change of the ground-truth disparity $D$ at the same pixel. With $\Delta \hat{D}_t(x)=\hat{D}_t(x)-\hat{D}_{t+1}(x)$, and $\Delta D_t(x)$ defined likewise,
\begin{equation}
    \text{TEPE}\big(\hat{D}, D\big) = \frac{1}{|\Omega|}\sum_{(x,t)\in\Omega}
        \big| \Delta\hat{D}_t(x) - \Delta D_t(x) \big|,
    \label{eq:tepe}
\end{equation}
where $\Omega$ is the set of valid pixel pairs. Following the released code, we divide by the number of nonzero errors, and we align the prediction by a single median scale per video, as for mACE. TEPE compares the prediction to the ground truth, as mACE does, but at a fixed pixel rather than along a point. On moving content, a pixel often passes from one surface to another between frames. The change measured there is then a depth edge, and the error mixes the spatial accuracy of that edge with the consistency of the depth. We therefore also evaluate \emph{tracked TEPE}, the same disparity error taken along the ground-truth correspondences of mACE. It differs from mACE only in comparing disparity changes rather than 3D displacements, and its changes under IPS closely follow those of mACE (\cref{tab:consistency_metrics}). Fixed-pixel TEPE shows the same ranking with smaller changes.

\paragraph{OPW.}
The optical-flow-based warping error of \citet{wang2022less} compares the prediction to itself along the optical flow,
\begin{equation}
    \begin{aligned}
        \text{OPW}_{t} &= \frac{1}{n}\sum_{i=1}^n
            M_{t+1 \Rightarrow t}^{(i)} \big|d_{t+1}^{(i)} -\hat{d}_{t}^{(i)} \big|, \\
        \text{OPW} &= \sum_{t=1}^{T-1} \text{OPW}_{t},
    \end{aligned}
    \label{eq:opw}
\end{equation}
where $\hat{d}_{t}$ is the predicted depth $d_t$ warped by the backward optical flow from frame $t+1$ to frame $t$, and $M_{t+1 \Rightarrow t}$ is a visibility mask computed from photometric warping discrepancies. OPW uses no ground truth and penalizes every change of depth along the flow, including the true change of a point moving toward or away from the camera. The ground-truth depth of such content therefore has a nonzero OPW, while a depth map that is constant in space and time has zero OPW.

\paragraph{TAE.}
The Temporal Alignment Error of \citet{chen2025video} reprojects the prediction of each frame into its neighbor with the camera motion and compares it to the prediction there,
\begin{equation}
    \begin{aligned}
    \mathrm{TAE} &= \frac{1}{2(T-1)}\sum_{t=1}^{T-1} \bigl[
        \operatorname{AbsRel}\bigl( f(\hat{x}_d^t, p^t), \hat{x}_d^{t+1} \bigr) \\
        &\qquad {}+ \operatorname{AbsRel}\bigl( f(\hat{x}_d^{t+1}, p_-^{t+1}), \hat{x}_d^{t} \bigr) \bigr],
    \end{aligned}
    \label{eq:tae}
\end{equation}
where $f$ reprojects depth between neighboring frames, $p^t$ denotes the camera of frame $t$ (intrinsics and pose), and $p_-^{t+1}$ the inverse of the camera of frame $t+1$, so that the second term carries the depth of frame $t+1$ back to frame $t$. As in the original evaluation, we use the ground-truth cameras and align each video by a single scale and shift in inverse depth. Reprojecting with the camera alone assumes a static scene: a point that moves between the two frames is compared with whatever surface lies at its reprojected position, so even the ground-truth depth has a nonzero TAE on moving content.

\paragraph{MFC.}
The Multi-Frame Consistency of \citet{shao2025learning} warps the prediction of one frame to the next and measures the discrepancy between the two predictions. Since no evaluation code is released, we implemented the warp with the ground-truth cameras, following the geometry described in the paper, after a single scale and shift per video. Like TAE, it assumes a static scene. On moving content it can prefer a depth map that is constant over time to the correct one, for example when the camera is fixed and an object moves in depth. Variants that warp with the optical flow instead (our interpretations, not part of the original definition) give IPS larger gains (VGGT-$\Omega$ on Sintel: $-14.2\%$ and $-16.3\%$, against $-1.4\%$).

\paragraph{Summary.}
OPW, TAE and MFC compare a prediction to itself, with flow or with the cameras, so on moving content they cannot tell a correct change of depth from an error, and they can favor depth that does not change. TEPE compares to the ground truth, but at a fixed pixel. mACE compares the predicted 3D displacement of each point with the true one along ground-truth correspondences: it penalizes depth that moves differently from the true points, while a depth error shared by both frames contributes only through the small change of viewing direction between them. For benchmarks that provide correspondences, we recommend mACE, or tracked TEPE as a simpler alternative in disparity.

\section{Implementation Details}
\label{supp:impl}
\paragraph{Clips.}
\emph{Sintel}: the 22 sequences of the MPI Sintel training set, as distributed with the evaluation code of MegaSaM~\citep{li2025megasam}, \ie all 23 except mountain\_1, which has no moving content: alley\_1, alley\_2, ambush\_2, ambush\_4, ambush\_5, ambush\_6, ambush\_7, bamboo\_1, bamboo\_2, bandage\_1, bandage\_2, cave\_2, cave\_4, market\_2, market\_5, market\_6, shaman\_2, shaman\_3, sleeping\_1, sleeping\_2, temple\_2 and temple\_3, each with all its frames (50, except ambush\_2, ambush\_4, ambush\_6 and market\_6 with 21, 33, 20 and 40).
\emph{Dynamic Replica}: 29 windows of 50 frames from the left camera of the training split, given as sequence (first frame), with $^\dagger$ marking the 8 windows below the motion threshold: 04ff5e-4 (250), 06bc33-3 (0), 0965b7-7 (150), 0fd775-3 (0), 14133e-4 (50)$^\dagger$, 146e05-3 (0), 174239-7 (250), 1a09c7-3 (200)$^\dagger$, 1b4c0f-3 (0)$^\dagger$, 1c2452-3 (200), 215734-4 (0), 25d740-3 (0), 273e91-4 (0)$^\dagger$, 2960d2-7 (150), 2fe30f-3 (0), 316818-3 (250)$^\dagger$, 3b846b-4 (50)$^\dagger$, 3c96e9-4 (250)$^\dagger$, 3e8038-7 (50), 4d7568-3 (250), 4fa07e-3 (0), 64a911-3 (200), 666155-3 (150), 672b18-3 (250), 677123-3 (0)$^\dagger$, 68c136-3 (250), 6af9cd-3 (250), 7663a1-4 (250) and 88f7d3-3 (250), all of type \texttt{obj}.
\emph{WorldTrack}: the first 128 frames of all 50 clips of Panoptic Studio and all 50 clips of ADT.
\emph{DAVIS}: the 50 sequences of DAVIS 2016~\citep{Perazzi2016}. The mask quality of \cref{tab:dynamic_mask_coverage} is measured on all 50, on their first 50 frames. The runtime of \cref{tab:runtime} is measured on the 10 sequences we processed with all three base models, at full length: dance-jump, dog, flamingo, horsejump-high, horsejump-low, paragliding-launch, rollerblade, scooter-gray, swing and tennis.

\subsection{Development Protocol}
\label{supp:protocol}
All design decisions were made on MPI Sintel, which is our development set. Dynamic Replica and the real-world subsets of WorldTrack took no part in development, and all results on them use the settings chosen on Sintel without change.

The stages up to and including pose smoothing were set during development on all 22 Sintel clips: detection prompts, boundary repair, piece decomposition, rotation averaging, positioning, grouping, linking, motion selection, and the parameters of pose smoothing. Four later choices were then made on a development split of 10 clips (alley\_1, alley\_2, ambush\_2, ambush\_4, bamboo\_2, cave\_2, market\_2, temple\_2, ambush\_6 and cave\_4), with a decision rule fixed before any result on the split was computed. The choices were the depth used to lift tracks for SQPnP, the pooling of the temporal median correction (median or mean), the degree of the local fit in pose smoothing (quadratic or constant), and the window $h$. An alternative replaced the current choice only if it reduced $\text{mACE}_1$ averaged over the three base models, did not increase $\text{mACE}_4$, and did not increase AbsRel or logRMSE for any model. The rule kept all four choices; for the window, see \cref{supp:sensitivity}. The window of the 3D trajectory smoothing baseline was selected on the same split (\cref{supp:sensitivity}).

The split consists of the clips that had been used for earlier choices, including $\sigma_r$ and the fade radius of the temporal median correction, which were set on ambush\_6 and cave\_4. It is the harder part of Sintel: for every base model, the raw $\text{mACE}_1$ of these clips is about twice that of the other 12. IPS gains more on the other 12 clips ($-30.5\%$ in $\text{mACE}_1$, averaged over the models) than on the split ($-23.2\%$), and its sensitivity to its parameters on Dynamic Replica is small (\cref{supp:sensitivity}).

\paragraph{Dynamic Replica clips.} We use 29 windows of 50 frames from the training split of Dynamic Replica (483 clips of 300 frames). They were selected from ground-truth statistics only, before IPS was developed: the dynamic objects must cover at least $10\%$ of the image in the ground-truth masks, at most $0.5\%$ of their pixels may lack ground-truth depth, and the mean frame-to-frame displacement of their ground-truth 3D tracks, relative to depth, must be at least $0.3$ times that of Sintel. From each clip we kept the window with the most motion, which gave 21 windows, and we added the 8 windows with the most motion below the motion threshold, from other clips. The motion statistic had a bug: it included track points that project outside the image, which inflates it for some windows by up to $10\times$. With the bug fixed, the motion of our 29 windows is $0.07$--$0.53$ times that of Sintel, and the same screen selects 21 windows from 14 clips, 11 of which are in our set. We kept the original set, since its selection depends on the ground truth only. No output of IPS, or of any base model, was used to select, add or remove a clip, and all 29 are reported.

No ground truth is used at inference for any reported number, except in the experiment with ground-truth masks (\cref{supp:dynamic_mask}). Ground truth is used only for evaluation and to select the windows of Dynamic Replica (\cref{subsec:benchmarks}).

\subsection{Piece Decomposition}
\label{supp:init}
\paragraph{Point tracking.}
We run AllTracker~\citep{harley2025alltracker} on the RGB frames alone. Queries are placed in every 5th frame and in the last frame, on every second pixel of the strict mask (below) in both rows and columns, and each query is tracked forward and backward through the whole video. The quality $q_\tau(t)$ of track $\tau$ in frame $t$ is the product of AllTracker's visibility and confidence if both are at least $0.7$, and zero otherwise.

\paragraph{Dynamic mask.}
Grounding DINO~\citep{liu2024grounding} proposes boxes for eight object categories, with the captions \emph{person}, \emph{dragon}, \emph{butterfly}, \emph{hand}, \emph{wooden staff}, \emph{sword}, \emph{apple} and \emph{round metal pendant}, in every 5th frame and in tiled crops every 10th frame. The categories were written for the content of Sintel (\cref{supp:dynamic_mask}). SAM2~\citep{ravi2025sam} segments each box, and CLIP verifies the segment: its category must score higher than every other category and than twelve descriptions of background content, such as a building facade, bamboo stalks or a rocky cave. Accepted segments are propagated over the video by SAM2.

A candidate is kept only if its tracks still move after compensating for camera motion, which we estimate from the depth and cameras of VGGT-$\Omega$~\citep{wang2026vggtomega}, refined on the background. A kept object stays in the mask for the whole video, including parts at rest. Motion can only reject candidates, so an object enters the mask only if Grounding DINO proposes it for one of the eight captions and CLIP accepts its segment. The captions are not exclusive: on DAVIS, the camel, the dog and the flamingo are proposed and accepted as \emph{dragon}, \emph{hand}, \emph{wooden staff} or \emph{sword}, while the cars are not proposed at all (\cref{supp:dynamic_mask}).

Later stages use a stricter mask, eroded by 3 pixels and without the pixels within 12 pixels of its edge whose depth exceeds $1.15$ times the median depth of the nearby interior. VGGT-$\Omega$ is used only in these front-end steps: the motion test, the depth check of the strict mask, and seeding the tracks used for boundary repair. Masks and tracks are therefore identical for every base model, which provides the depth and cameras for everything else.

\paragraph{Boundary repair.}
At object silhouettes, monocular depth bleeds between foreground and background. Unlike isolated flicker, this error is spatially coherent along a piece's edge, so a robust plane fit cannot reject it, and it tilts the local planes of pieces that touch the boundary. Inspired by \citet{bian2026modeling}, we correct a band of mask pixels next to the edge in two directions, with planes fitted in inverse depth. Toward the foreground, three passes of increasing reach (3, 6 and 24 pixels) move edge pixels that lie clearly behind a plane fitted to the mask's interior toward that plane. Each pass covers a wider band and fits its plane to a larger interior region, the widest pass acts at half strength, and the correction is weighted by how much closer the pixel's color is to the foreground than to the background. Toward the background, an edge pixel whose color matches the background takes the depth of a plane fitted to the far side of the exterior, but only if that depth is confirmed in other frames: reprojected with the base model's cameras, the pixel must match the background's color in several frames, and match it better than when it follows its nearest foreground track. The repaired depth is used only in motion estimation, for the local planes and for lifting tracks in the relative motion estimation (\cref{supp:rotation_averaging}). The output corrects the original depth.

\paragraph{Piece clustering.}
In frame $t$, a track $\tau$ is described by
\begin{equation}
    f_\tau(t)=\left(\frac{\tau_x}{\sqrt{S}},\, \frac{\tau_y}{\sqrt{S}},\, \frac{L_\tau}{100},\, \frac{a_\tau}{100},\, \frac{b_\tau}{100},\, w_d\log z_\tau\right),
    \label{eq:track_feature}
\end{equation}
where $(\tau_x,\tau_y)$ is its pixel position, $(L_\tau,a_\tau,b_\tau)$ its CIELAB color~\citep{achanta2012slic} and $z_\tau$ the base model's depth at the track, all in frame $t$, and $S$ is the target piece area. We set $S=330$ pixels and $w_d=3$ in all experiments. The number of clusters is $K=\lceil A_{\max}/S\rceil$, where $A_{\max}$ is the largest mask area over all frames. The cost of assigning track $\tau$ to cluster $k$ is
\begin{equation}
    C(\tau,k)=\sum_{t=1}^T w_{\tau}(t)\, \big\| f_\tau (t) - c_k(t) \big\|_2^2,
    \label{eq:k_means_cost}
\end{equation}
where $c_k(t)$ is the $w$-weighted mean of the features of cluster $k$ in frame $t$. The weight $w_\tau(t)$ is the mask area that track $\tau$ represents in frame $t$: every mask pixel $x$ splits one unit among its 4 nearest tracks, in proportion to
\begin{equation}
    \frac{q_{\tau}(t)}{\max\big(\|x-x_{\tau}(t)\|_2,\, 0.5\big)^2},
    \label{eq:pixel_vote}
\end{equation}
where $x_{\tau}(t)$ is the position of $\tau$ in frame $t$, and $w_{\tau}(t)$ sums the shares that $\tau$ receives. A track that is not visible in a frame, for instance because it is occluded, has $w_\tau(t)=0$ there. We run k-means with farthest-point seeding for at most 60 iterations. Each track thus receives a single label for the whole video, so the same label in two frames denotes the same piece. Each pixel then takes the label voted by its 16 nearest tracks, weighted by tracking quality, inverse squared distance, and color and depth similarity, followed by an edge-aware Potts smoothing and the removal of components smaller than 16 pixels.

\subsection{Rotation Averaging}
\label{supp:rotation_averaging}
\paragraph{Canonical tracks.}
A track is a canonical track of its piece if, in at least two frames, it lies inside the piece with positive tracking quality and positive boundary-repaired depth. We keep at most 128 canonical tracks per piece, preferring tracks visible in the most frames, which maximizes the overlap between frames.

\paragraph{Local planes.}
For every piece and every frame in which it appears, we fit a plane to the boundary-repaired depth of up to 96 pixels sampled from the piece, with a Cauchy loss on log depth weighted by the model's confidence. A robust fit over the whole piece suppresses the per-pixel flicker that a single depth sample under a track carries. To lift the tracks for SQPnP, we combine both sources by their geometric mean, $z=\sqrt{z_{\mathrm{rep}}\, z_{\mathrm{plane}}}$, where $z_{\mathrm{rep}}$ is the repaired depth at the track and $z_{\mathrm{plane}}=1/(q^\top\tilde{x})$ is the depth at which the track's viewing ray meets the local plane, with $q$ the inverse-depth coefficients of the plane and $\tilde{x}$ the homogeneous pixel position of the track. Lifting with the plane depth alone is worse on average, and lifting with the repaired depth alone failed the decision rule on the development split (\cref{supp:protocol}).

\paragraph{Frame graph.}
Two frames of a piece are connected if they share at least 12 canonical tracks. These graphs are nearly cliques, so we thin them. If the piece appears in at most 12 frames, all edges are kept. Otherwise, we keep one eighth of the frame pairs, selected by a fixed hash of the pair so that runs are deterministic, and the edge from every frame to its nearest frame in time. If the thinned graph has more connected components than the original one, we add back eligible pairs, in order of their number of shared tracks, until the components agree. Both directions of a kept pair are used.

\paragraph{Relative rotations.}
For every edge $(a,b)$, RANSAC SQPnP~\citep{terzakis2020consistently} estimates the relative motion from the canonical tracks lifted to 3D in frame $a$ to their 2D positions in frame $b$. Matching to 2D positions uses depth only in frame $a$, so the estimate does not depend on the depth of frame $b$. A 3D--3D alignment (Kabsch) that uses the depth of both frames is worse on average ($-24.9\%$ against $-26.0\%$ in $\text{mACE}_1$ on Sintel, averaged over the base models; \cref{supp:ablations}). The first RANSAC trial fits all shared tracks, and up to 64 further trials fit 6 randomly sampled tracks each. A track is an inlier if it reprojects within 1.5 pixels and lies in front of the camera. An edge is kept only if its best fit has at least 12 inliers and at least half of the shared tracks, and the final motion is refit by SQPnP on the inliers. Composed with the base model's cameras, it gives the relative motion $M_{ab}$ of the piece, of which we keep the rotation $R_{ab}$.

\paragraph{Spectral solution.}
Let $n$ be the number of frames in which the piece appears. Stacking $\mathbf{R}=[R_1;\dots;R_n]\in\mathbb{R}^{3n\times 3}$, the objective of \cref{eq:rotation_averaging} equals $\operatorname{tr}(\mathbf{R}^\top L\mathbf{R})$ up to a constant, where the block Laplacian $L\in\mathbb{R}^{3n\times 3n}$ accumulates, for every edge $(a,b)$,
\begin{equation}
    \begin{aligned}
        L_{aa} &\mathrel{+}= I_3, & L_{bb} &\mathrel{+}= I_3,\\
        L_{ba} &\mathrel{-}= R_{ab}, & L_{ab} &\mathrel{-}= R_{ab}^\top .
    \end{aligned}
    \label{eq:laplacian}
\end{equation}
Relaxing $R_a\in\mathbf{SO}(3)$ to $\mathbf{R}^\top\mathbf{R}=nI_3$, the minimizer is given by the three eigenvectors of $L$ with the smallest eigenvalues, scaled by $\sqrt{n}$~\citep{martinec2007robust}. We resolve their common reflection, project each $3\times3$ block to $\mathbf{SO}(3)$, and fix the gauge by $R_a\leftarrow R_aR_1^\top$, so that rotations are relative to the earliest frame of each connected component. The objective is not robust to outlier edges. Outliers are rejected per edge by RANSAC and, after positioning, by motion selection (\cref{supp:gate}).

\subsection{Depth-Anchored Positioning}
\label{supp:positioning}
\paragraph{Ray term.}
Since rotations preserve norms, the residual of $E_{\mathrm{ray}}$ equals GLOMAP's world-space residual, with the ray rotated by $Q_a$. Each scale $\lambda_{k,a}$ appears in a single term of $E_{\mathrm{ray}}$, $\|u_{k,a}-\lambda X^{c}_{k,a}\|_2^2$ is convex in $\lambda$, and $\rho$ is increasing, so substituting the minimizer
\begin{equation}
    \lambda_{k,a}=\max\!\left(\frac{u_{k,a}^\top X^{c}_{k,a}}{\|X^{c}_{k,a}\|_2^2},\,0\right)
    \label{eq:lambda_closed_form}
\end{equation}
leaves the minimum over $(P_k,t_a)$ unchanged~\citep{golub2003separable}. GLOMAP instead keeps these scales as optimization variables. With the optimal scale, the residual depends only on the angle $\theta_{k,a}$ between $u_{k,a}$ and $X^{c}_{k,a}$~\citep{zhuang2018baseline,pan2024global},
\begin{equation}
    \min_{\lambda\ge 0}\left\|u_{k,a}-\lambda X^{c}_{k,a}\right\|_2=
    \begin{cases}
        \sin\theta_{k,a}, & \theta_{k,a}<\pi/2,\\
        1, & \theta_{k,a}\ge\pi/2.
    \end{cases}
    \label{eq:sin_residual}
\end{equation}
The residual is therefore bounded, which makes it robust to outliers, and $\sigma_b$ acts as an angular tolerance. We set $\sigma_b=1.5/\sqrt{f_x f_y}$, which corresponds to about $1.5$ pixels.

\paragraph{Scale ambiguity.}
The map $(P_k,t_a)\mapsto(sP_k,\,s\,t_a+(1-s)\,c_a)$ scales every $X^{c}_{k,a}$ by the same $s>0$ and leaves $E_{\mathrm{ray}}$ unchanged, the size--distance ambiguity of a moving object. Beyond this scale, the rays constrain the depth of a piece only through small changes in its apparent size, which is weak for small pieces. $E_{\mathrm{depth}}$ fixes the scale and anchors the piece in every frame. Because the canonical points are shared, the anchors of all frames are combined into a single rigid shape, so $E_{\mathrm{depth}}$ also averages the per-frame depth of the piece. Its overall distance in each frame, set by $t_a$, is still determined mostly by the anchors of that frame, and the remaining fluctuations are reduced by pose smoothing.

\paragraph{Depth anchors.}
The anchor depth is $z^0_{k,a}=1/(q_a^\top\tilde{x}_{k,a})$, the depth at which the viewing ray of track $k$ meets the local plane of the piece in frame $a$ (\cref{supp:rotation_averaging}). The noise level $\sigma_d$ is set per piece and frame. It combines the base model's confidence at the piece, normalized within each solve, with how well the local plane describes the depth of the piece in that frame, so that pieces with low confidence or poorly described by a plane are anchored more weakly. Anchoring to the depth at the tracks instead of the plane depth is worse on average ($-25.0\%$ against $-26.0\%$ in $\text{mACE}_1$ on Sintel, averaged over the base models), mainly on the hardest clips of the development split; on the other 12 Sintel clips, the two are on par (\cref{supp:ablations}).

\paragraph{Weights and optimization.}
Each observation is weighted by the area of its piece in that frame divided by the number of observations there, and the weights are normalized within each solve, so that densely tracked regions do not dominate a piece. We initialize the points and translations from the depth anchors by alternating median updates, and minimize $E_{\mathrm{ray}}+E_{\mathrm{depth}}$ with Levenberg--Marquardt, solving each step exactly via the Schur complement on the point variables. A step that would make any depth nonpositive leaves $E_{\mathrm{depth}}$ undefined and is rejected, so the solution keeps all depths positive. If the initialization itself places a point behind the camera, we first move it along the optical axes of the cameras until all depths are positive.

\paragraph{Relation to GLOMAP.}
Like GLOMAP, we fix the rotations and solve for positions and points jointly. Our formulation differs in four ways. (i)~$E_{\mathrm{depth}}$ fixes the scale of each moving piece and combines the depth of all frames. (ii)~The per-observation scales $\lambda_{k,a}$ are eliminated in closed form instead of optimized. (iii)~Both terms are normalized by their expected noise and use the pseudo-Huber loss, so no trade-off weight is tuned. (iv)~Since depth is available, we initialize from the depth anchors instead of randomly, and weight observations by area.

\subsection{Motion Grouping}
\label{supp:motion_grouping}
\paragraph{Piece centers.}
For each piece $p$ and frame $a$, the center $m_{p,a}$ is the mean of the canonical tracks of $p$, lifted to 3D with its local plane in frame $a$ (\cref{supp:rotation_averaging}) and expressed in world coordinates with the base model's camera. A center is defined only in frames where the piece has at least 6 canonical tracks.

\paragraph{Compatibility.}
Two pieces $p$ and $q$ are candidates for merging if they share a boundary in at least 3 frames. Let $\mathcal{A}_{pq}$ be the frames in which both centers are defined and $d_{pq,a}=\|m_{p,a}-m_{q,a}\|_2$. The pieces are compatible if $|\mathcal{A}_{pq}|\geq4$ and
\begin{equation}
    \operatorname{MAD}_{a\in\mathcal{A}_{pq}}\big(d_{pq,a}\big)\le \epsilon\,\bar{z}_{pq},
    \label{eq:grouping_compat}
\end{equation}
where $\operatorname{MAD}$ is the median absolute deviation, $\bar{z}_{pq}$ is the median depth of the two centers, and $\epsilon=0.03$. The threshold scales with depth because the error of a lifted center grows with its depth.

\paragraph{Merging.}
A constant distance between centers is necessary but not sufficient for a shared motion. We therefore merge greedily, in order of increasing relative deviation $\operatorname{MAD}(d_{pq,a})/\bar{z}_{pq}$, and accept a merge of two groups only if every pair of pieces across the groups that has at least 4 common frames is compatible (complete linkage). A group may contain at most 32 pieces, which limits the damage of a wrong merge that would force one rigid motion onto parts that move differently.

\paragraph{Solving the groups.}
Each group repeats the relative-rotation estimation, rotation averaging and positioning on the pooled canonical tracks of all its pieces. Every piece keeps its own local planes as depth anchors. The pooled tracks span a wider part of the object, which gives SQPnP a wider spatial support for the rotation and lets the rays constrain the depth of the group more strongly than that of a single piece. For each edge, the SQPnP fit uses up to 512 of the shared tracks, evenly subsampled, with the same RANSAC as for single pieces (\cref{supp:rotation_averaging}).

\subsection{Linked Positioning}
\label{supp:linked_positioning}
\paragraph{Scopes.}
Positioning is solved at three increasing scopes: each piece alone, each motion group on its pooled tracks, and finally all groups of a connected neighborhood jointly, starting from the group solutions.

\paragraph{Link selection.}
Links are considered between pieces in different groups that share a boundary in at least 3 frames. For such a pair, we take as reference the frame in which both pieces have the most canonical tracks, and try pairs of canonical tracks, one from each piece, in order of decreasing image distance in that frame, so that their distance is sensitive to the relative placement of the two groups. A pair becomes a link if, over at least 4 frames in which both tracks are observed, their distance in the base depth, measured through the local planes, stays nearly constant: it must pass the distance test of motion grouping ($\epsilon=0.03$, \cref{supp:motion_grouping}), and the median absolute deviation of its log distance must not exceed $\sigma_\ell$. Each piece pair receives at most 6 links, and a track takes part in at most one of them. Pieces without a passing pair remain unlinked.

This condition is much weaker than a shared motion. A link only asks two specific points to keep their distance, whereas grouping imposes one rigid motion and thus fixes the distances between all points of the merged pieces. Links therefore hold between compatible pieces that grouping kept apart because of complete linkage or the group-size cap, and across joints of articulated objects, where the two parts move differently but points near the joint keep their distance.

\paragraph{Free rest length.}
The rest length $\eta_\ell$ is free because the true distance is unknown. The local planes measure it with per-frame noise, and fixing it to that estimate would impose it as a shape constraint competing with the depth anchors. A free $\eta_\ell$ only requires the distance to stay constant over time, the same condition used to select the link. For a quadratic loss, the optimal $\eta_\ell$ is the mean log distance over the frames, and $E_{\mathrm{link}}$ becomes its variance over time.

\paragraph{Tolerance and weights.}
$\sigma_\ell$ acts as a tolerance on the log distance rather than as its expected noise. We set $\sigma_\ell=\max\big(0.15,\, 0.005\,\bar{z}_\ell/\bar{d}_\ell\big)$, where $\bar{z}_\ell$ is the median of mean depth of the two tracks and $\bar{d}_\ell$ their median distance over their common frames. The second term is the change of the log distance caused by a depth error of $0.5\%$, which matters for short links far from the camera. The weight $w_\ell=\tfrac12\big(A_p/n_p+A_q/n_q\big)$ distributes the area $A_p$ of each piece, summed over its frames, over its $n_p$ links, so that pieces with many links do not dominate.


\subsection{Motion Selection}
\label{supp:gate}
\paragraph{Acceptance test.}
A motion is accepted only if it places every canonical point of the piece in front of the camera in every frame in which the piece is observed. The shared motion of the group and its links replaces the piece's own motion only if, in addition, the reprojection errors of the piece's canonical tracks under the shared motion have a median of at most $\max(3\,\text{px},\, e_{\mathrm{own}}+1\,\text{px})$, where $e_{\mathrm{own}}$ is the median error under the piece's own motion, and a 90th percentile of at most 10 pixels. The floor of 3 pixels keeps a shared motion from being rejected over a fraction of a pixel when the piece's own motion fits its few tracks almost exactly. If the shared motion fails, the piece keeps its own motion, and if that also fails, the piece keeps its raw depth.

\paragraph{Effect of the test.}
Always adopting the shared motion is more consistent on average over the three base models ($-27.6\%$ against $-26.0\%$ in $\text{mACE}_1$ on Sintel), but the average hides failures. A wrong shared motion corrupts the depth of the clips it affects. On alley\_2, the consistency gain of VGGT-$\Omega$ disappears ($+1.4\%$ in $\text{mACE}_1$ relative to the raw prediction, against $-34.1\%$ with the test), and on temple\_3, the logRMSE of DA3-Nested increases by $16.2\%$ relative to the raw prediction, against no change with the test. Without the test, VGGT-$\Omega$ is also less consistent on average ($-21.7\%$ against $-23.3\%$), and the logRMSE of both VGGT-$\Omega$ and DA3-Nested ends above that of their raw predictions ($+0.1\%$ and $+1.7\%$). Since our aim is consistency without loss of accuracy, we keep the test.

\subsection{Temporal Pose Smoothing}
\label{supp:pose_smoothing}
\paragraph{Smoothing the center.}
For a piece with canonical points $\{P_k\}$, let $\bar{P}$ be their mean and $y_s=R_s\bar{P}+t_s$ the center of the piece in frame $s$. For each frame $a$, we fit a quadratic in $s-a$ to the centers $y_s$ of the frames within $|s-a|\leq 3\sigma_t$, with weights
\begin{equation}
    \kappa_s\exp\!\left(-\frac{(s-a)^2}{2\sigma_t^2}\right),
    \label{eq:smoothing_weights}
\end{equation}
where $\kappa_s=1/\big(1+(e_s/1.5\,\text{px})^2\big)$ down-weights frames in which the tracks of the piece reproject poorly, with $e_s$ their median reprojection error. The value of the fit at $s=a$ is the smoothed center $\hat{y}_a$. We set $\sigma_t=1.5$ frames, so the window spans $\pm4$ frames and scales with $\sigma_t$ (sensitivity in \cref{tab:sensitivity}). A frame with fewer than four frames in its window keeps its pose. Replacing the local quadratic with a local constant, \ie the weighted average of the centers with the same weights, gives up short-gap consistency ($-23.8\%$ against $-26.0\%$ in $\text{mACE}_1$ on Sintel) at equal accuracy and slightly better consistency at gap 4 ($-16.2\%$ against $-15.6\%$). It also failed the decision rule on the development split (\cref{supp:protocol}).

\paragraph{Smoothing the rotation.}
Rotations cannot be averaged entry-wise, so we smooth them in the tangent space of $\mathbf{SO}(3)$ at the current rotation $R_a$. For each frame $s$ in the window, the offset
\begin{equation}
    \omega_s=\log\!\left(R_sR_a^\top\right)\in\mathbb{R}^3
    \label{eq:rotation_offset}
\end{equation}
is the axis-angle vector of the rotation that takes $R_a$ to $R_s$, with $\omega_a=0$. Here $\log$ and $\exp$ map between rotation matrices and axis-angle vectors. We fit the same weighted quadratic to these vectors and map its value $\hat{\omega}_a$ at $s=a$ back to the group, $\hat{R}_a=\exp(\hat{\omega}_a)\,R_a$. Since the rotations of a piece change little between neighboring frames, the offsets remain small, far from rotation angles of $\pi$, where the logarithm is discontinuous.

\paragraph{Interpolation.}
For a fraction $f\in[0,1]$, the rotation follows the geodesic from $R_a$ toward $\hat{R}_a$, and the center moves on a straight line,
\begin{equation}
    \begin{aligned}
        R_a(f) &= \exp\!\left(f\,\hat{\omega}_a\right)R_a,\\
        y_a(f) &= (1-f)\,y_a+f\,\hat{y}_a,
    \end{aligned}
    \label{eq:pose_interpolation}
\end{equation}
and the translation follows from both, $t_a(f)=y_a(f)-R_a(f)\bar{P}$. Interpolating the center rather than $t_a$ keeps the piece rotating about its own center, so a small rotation correction barely moves it in the image. The values $f=0$ and $f=1$ give the current and the smoothed pose.

\paragraph{Choosing the fraction.}
All frames of a piece share one fraction $f$. We lift the tracked points of the piece with the raw depth and measure how far their projections move relative to $f=0$. We take $f=1$ if the displacements stay within $\tau=3$ pixels at the median and $2\tau$ at the 90th percentile, with all depths positive, and otherwise the largest $f$ that satisfies these bounds, found by bisection. Since $f=0$ always qualifies, smoothing never moves the projections beyond these bounds. A frame in which any sampled pixel of the piece, lifted with the raw depth and moved with the smoothed pose, would fall behind the camera keeps its unsmoothed pose.

\paragraph{Role of the rigid model.}
Smoothing can be bounded in the image only because each piece is a rigid set of points whose motion is defined in every frame, which lets us measure its effect on all tracked points at once. Removing it costs a large part of the consistency gain ($-15.5\%$ against $-26.0\%$ in $\text{mACE}_1$ on Sintel) and some accuracy, with or without rotations (\cref{supp:ablations}). It complements rotation averaging rather than replacing it. Without smoothing, averaged rotations still improve over translation-only motion ($-15.5\%$ against $-12.9\%$), while chained rotations bring no gain at all ($+1.2\%$ relative to the raw prediction).

\subsection{Temporal Median Correction}
\label{supp:tmc}
\paragraph{Transfer between frames.}
For a track $\tau$ observed at pixel $x_{\tau,s}$ in frame $s$, with $\tilde{x}_{\tau,s}=[x_{\tau,s}^\top,1]^\top$, the lifted point and its position in frame $a$ under the motion of the piece are
\begin{equation}
    \begin{aligned}
        X_{\tau,s} &= c_s+z_{\tau,s}\,Q_sK_s^{-1}\tilde{x}_{\tau,s},\\
        X_{\tau,s\to a} &= R_aR_s^\top\left(X_{\tau,s}-t_s\right)+t_a ,
    \end{aligned}
    \label{eq:tmc_transfer}
\end{equation}
which applies $M_aM_s^{-1}$ to the lifted point. The predicted depth is $\hat{z}_{\tau,s\to a}=[Q_a^\top(X_{\tau,s\to a}-c_a)]_z$, and $\hat{z}_{\tau,a\to a}=z_{\tau,a}$. Transferred depths that are not positive are discarded.

\paragraph{Valid tracks.}
We use every track of a piece, not only its canonical tracks; using only the canonical tracks reduces the gap-1 gain from $26.0\%$ to $22.5\%$ on Sintel, averaged over the base models. A track is valid in frame $s$ if it has positive tracking quality, lies inside the image and the strict mask (\cref{supp:init}), has positive raw depth, and its piece has a selected motion in frame $s$ (\cref{supp:gate}). The median for frame $a$ is taken over the frames within $\pm h$ of $a$ in which the track is valid, including $a$ itself. With $h=5$, it is taken over at most $11$ predictions.

\paragraph{Median and log ratios.}
A mean instead of the median lets wrong predictions through, from occlusions, tracking errors or a poorly estimated frame of motion. It halves the logRMSE gain ($-0.37\%$ against $-0.74\%$), and the logRMSE of VGGT-$\Omega$ ends above that of its raw prediction ($+1.1\%$). Weighting the mean by depth similarity, with the weight of Robust CVD, keeps the logRMSE gain, but loses consistency ($-23.9\%$ against $-26.0\%$ in $\text{mACE}_1$) and part of the AbsRel gain. Since the corrections are log ratios, they do not depend on the units of the depth of each model.

\paragraph{Dense correction.}
Each pixel $x$ of a piece with a selected motion averages the corrections of its $8$ nearest valid tracks $i$ on the same piece,
\begin{equation}
    \begin{aligned}
        \Delta(x) &= \phi(x)\,\frac{\sum_i w_i\,\Delta_i}{\sum_i w_i},
        \qquad w_i = \frac{\alpha_i}{\max{\big(0.5, d_i\big)^2}},\\
        \alpha_i &= \exp\!\left(-\frac{(\log z(x) - \log z_i)^2}{2\sigma_r^2}\right),\\
        \phi(x) &= g(d_{\min})\cdot \max_i \alpha_i ,
    \end{aligned}
    \label{eq:tmc_dense}
\end{equation}
where $d_i$ is the image distance to track $i$, $d_{\min}$ the distance to the nearest one, and $z(x)$, $z_i$ are raw depths. The depth similarity $\alpha_i$ keeps a correction from crossing a depth edge inside the piece, with $\sigma_r=0.02$. The normalized weights decide which tracks a pixel follows, but not how much to trust the result. The support $\phi(x)$ expresses this trust. Its distance factor $g$ equals one up to $4$ pixels from the nearest track and falls linearly to zero at $8$ pixels, and its depth factor is close to one only if at least one neighbor lies on the surface of the pixel. The depth factor matters more: without it, the logRMSE gain drops from $0.74\%$ to $0.62\%$, and without the whole support $\phi$, to $0.51\%$, while consistency is unchanged. Replacing the Gaussian $\alpha_i$ by the depth-similarity weight of Robust CVD performs on par. The values of $\sigma_r$ and of the fade were set during development (\cref{supp:protocol}), and IPS is insensitive to them on held-out data (\cref{tab:sensitivity}).

The output depth is $D(x)=z(x)\exp(\Delta(x))$, where $z(x)$ is the original depth. Pixels without a valid track of their piece in the frame, pixels of pieces without a selected motion, and pixels outside the mask keep their original depth. Applying the correction to the boundary-repaired depth instead of the original makes the output less accurate than the raw prediction (logRMSE $+1.5\%$), which is why the repaired depth is used only for motion estimation.

\paragraph{Rendering from the positioned geometry.}
Instead of correcting the original depth, the depth could be rendered from the estimated geometry. We compare two such alternatives with the temporal median correction, all three using the same motion and the same coverage (\cref{tab:rendering}).

\emph{Canonical planes} render the depth of each piece from one plane, fitted to its canonical points in the piece's own frame and posed in every frame by its motion; each pixel takes the depth at which its viewing ray meets the posed plane. The plane is then refined so that the depths it renders at the positioned canonical points match their depths over all frames, and it is rejected if it does not lie in front of the camera at the corners of the piece in every frame. \emph{Local planes} keep the temporal median correction unchanged, but apply it to the depth of the per-frame local planes of \cref{supp:rotation_averaging} instead of the raw depth.

\begin{figure*}
  \centering
  \includegraphics[width=\linewidth]{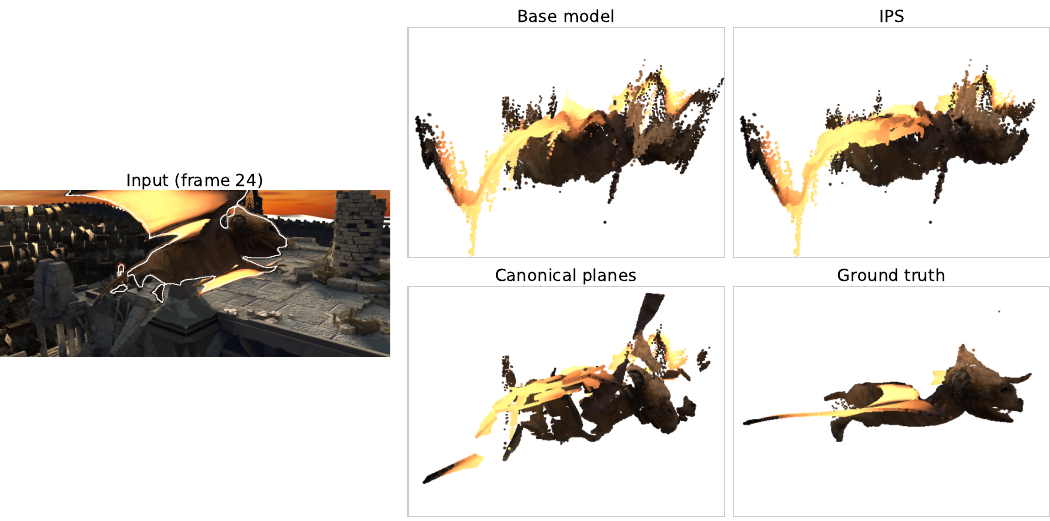}
  \caption{Rendering from canonical planes on Sintel temple\_2 (VGGT-$\Omega$, frame 24), shown as point clouds from the same viewpoint, with the input frame and its dynamic mask (white). Since each plane is fitted on its own, the planes of neighboring pieces do not meet: the dragon breaks into overlapping sheets, and part of a wing separates from the body. IPS corrects the base depth and keeps its continuous surface, including the base model's error in the shape of the wing, which it cannot remove since it is shared by all frames. On this clip, both outputs reach similar accuracy and consistency, so per-pixel metrics barely register the discontinuities.}
  \label{fig:rendering}
\end{figure*}

Both alternatives improve consistency, but neither preserves accuracy on every model. Rendering from canonical planes is slightly more accurate than IPS on DA3-Nested and MegaSaM and more consistent at gap 4, but it is less consistent at gap 1 for every model, and it degrades VGGT-$\Omega$, the most accurate base model, below its raw prediction (logRMSE $+6.4\%$). A plane per piece cannot represent the non-planar detail of the base prediction, and since each plane is fitted on its own, nothing forces the planes of neighboring pieces to meet, which leaves depth discontinuities at piece borders (\cref{fig:rendering}). The local planes reach a consistency similar to IPS on DA3-Nested and MegaSaM, but are less accurate on every model, and also degrade VGGT-$\Omega$ below its raw prediction (logRMSE $+5.9\%$). Correcting the raw depth is the only option that improves both accuracy and consistency for all three base models.

\begin{table}
    \caption{Rendering depth from the positioned geometry vs.\ the temporal median correction (IPS) on Sintel (22 clips), per base model. \emph{Local planes}: the temporal median correction applied to the per-frame local planes instead of the raw depth. \emph{Canonical planes}: depth rendered from one plane per piece, posed by its motion. All rows use the same motion and coverage. Each cell is the change relative to the raw prediction (\%; $\delta_{1.25}$ in percentage points; raw values in \cref{tab:quantitative}).}
    \label{tab:rendering}
    \centering
    \footnotesize
    \setlength{\tabcolsep}{3pt}
    \begin{tabular}{@{}lrrrrr@{}}
      \toprule
      Method & AbsRel$\downarrow$ & logRMSE$\downarrow$ & $\delta_{1.25}\uparrow$ & $\text{mACE}_1\downarrow$ & $\text{mACE}_4\downarrow$ \\
      \midrule
      \multicolumn{6}{@{}l}{\emph{VGGT-$\Omega$}} \\
      Local planes     & $+1.6$ & $+5.9$ & $-0.17$ & $-20.8$ & $-15.4$ \\
      Canonical planes & $+2.7$ & $+6.4$ & $-0.22$ & $-15.8$ & $-14.5$ \\
      IPS              & $\mathbf{-3.9}$ & $\mathbf{-0.2}$ & $\mathbf{-0.03}$ & $\mathbf{-23.3}$ & $\mathbf{-17.1}$ \\
      \midrule
      \multicolumn{6}{@{}l}{\emph{DA3-Nested}} \\
      Local planes     & $-0.5$ & $-0.1$ & $+0.29$ & $\mathbf{-26.9}$ & $-14.1$ \\
      Canonical planes & $\mathbf{-1.3}$ & $\mathbf{-0.6}$ & $\mathbf{+0.64}$ & $-22.7$ & $\mathbf{-16.5}$ \\
      IPS              & $-0.7$ & $\mathbf{-0.6}$ & $+0.38$ & $-26.3$ & $-14.0$ \\
      \midrule
      \multicolumn{6}{@{}l}{\emph{MegaSaM}} \\
      Local planes     & $-1.7$ & $-0.7$ & $+0.19$ & $-28.1$ & $-15.5$ \\
      Canonical planes & $\mathbf{-2.7}$ & $-0.5$ & $\mathbf{+0.77}$ & $-26.8$ & $\mathbf{-19.8}$ \\
      IPS              & $-2.2$ & $\mathbf{-1.4}$ & $+0.39$ & $\mathbf{-28.4}$ & $-15.7$ \\
      \bottomrule
    \end{tabular}
\end{table}

\section{Additional Ablations}
\label{supp:ablations}
\Cref{tab:ablations_per_model} breaks down the ablation of \cref{tab:ablations} per base model. Most conclusions hold for every model, with three exceptions. Without motion averaging, the pairwise motions still improve MegaSaM ($-14.6\%$ in $\text{mACE}_1$), so the failure of this variant comes from VGGT-$\Omega$ and DA3-Nested. Translation averaging is competitive on MegaSaM, more consistent at gap 4 and more accurate in AbsRel, but less accurate in logRMSE, while it fails on the other two models. Without motion selection, DA3-Nested and MegaSaM gain consistency on average, but VGGT-$\Omega$ loses it (\cref{supp:gate}).

The components fall into two groups (\cref{tab:ablations_additional}). Re-running the full method with recomputed tracks changes the average gap-1 gain by $0.1$ points, and individual clips by $1.2\%$ at the median, which sets the scale of run-to-run variation. Positioning, grouping, pose smoothing, transferring depth with the motion of each piece rather than with the cameras alone, and using all tracks of a piece carry the gain: removing any of them costs $3.5$ to $25$ points of $\text{mACE}_1$ on average. The other components change the average by about a point or less. Some are safeguards: without motion selection or without the image bound in smoothing, IPS is slightly more consistent on average but fails on individual clips (\cref{supp:gate}; up to $+18\%$ in $\text{mACE}_1$ on VGGT-$\Omega$ ambush\_2 without the bound). Others protect accuracy: the support of the dense correction leaves consistency unchanged but improves logRMSE.

Rotation averaging is one part of motion averaging in IPS. Positioning averages the translations and the canonical points of all frames jointly, and it carries most of the gain: without any averaging, the pairwise motions are worse than the raw prediction, and without positioning, or with classical translation averaging instead, most of the gain is lost (\cref{tab:ablations}). For the rotations, the classical alternative to averaging is to chain the measured relative rotations along a spanning tree of the frame graph~\citep{singer2011angular}. Averaging treats all measured edges as equally reliable, and under this premise the natural tree is the breadth-first tree rooted at the earliest frame, which composes the fewest measurements between that frame and every other frame. This is the chained variant of \cref{tab:ablations}. It uses the same measurements as averaging, but only along one path to each frame, ignoring every cycle, and it loses 40\% of the gap-1 gain on average and between a third and a half for each base model (\cref{tab:ablations_per_model}).
Discarding the rotations altogether, \ie translation-only motion, is a weaker model of the motion of a piece, and it is significantly less consistent than averaging for DA3-Nested and MegaSaM (\cref{tab:ablations_additional}, per-clip Wilcoxon, $p < 0.01$ for both). Once the rotations are estimated, the measurements of different frame pairs must be combined: chaining them improves consistency over the raw prediction but loses accuracy on VGGT-$\Omega$ (logRMSE $+1.0\%$), whereas averaging improves both.
Averaging also requires no choice of tree. The measured edges need not be equally reliable, however: SQPnP sees a piece under similar viewpoints between nearby frames, and under larger changes of pose and appearance between distant ones. Accounting for the reliability of each edge, in the averaging or in the choice of edges, is a natural extension that we leave to future work.

\begin{table}[t]
    \caption{Ablation on Sintel (22 clips) per base model, with the rows of \cref{tab:ablations}. Each entry is the change relative to the raw prediction of that model (\%; $\delta_{1.25}$ in percentage points).}
    \label{tab:ablations_per_model}
    \centering
    \footnotesize
    \setlength{\tabcolsep}{2.5pt}
    \begin{tabular}{@{}lrrrrr@{}}
      \toprule
       & \multicolumn{3}{c}{Accuracy} & \multicolumn{2}{c}{mACE} \\
      \cmidrule(lr){2-4}\cmidrule(lr){5-6}
      Variant & AbsRel & logRMSE & $\delta_{1.25}$ & gap 1 & gap 4 \\
      \midrule
      \multicolumn{6}{@{}l}{\emph{VGGT-$\Omega$}} \\
      Full method & $-3.9$ & $-0.2$ & $-0.03$ & $-23.3$ & $-17.1$ \\
      w/o motion averaging & $+15.3$ & $+10.0$ & $-0.46$ & $+66.7$ & $+36.1$ \\
      w/o rotation averaging & $-1.2$ & $+1.0$ & $-0.05$ & $-11.8$ & $-5.5$ \\
      w/o positioning & $-2.5$ & $+0.2$ & $-0.05$ & $-19.2$ & $-9.6$ \\
      w/o motion grouping & $-2.5$ & $+0.4$ & $-0.04$ & $-19.9$ & $-10.9$ \\
      w/o linked positioning & $-3.5$ & $-0.1$ & $-0.03$ & $-21.4$ & $-15.2$ \\
      translation averaging & $+12.7$ & $+9.0$ & $-0.49$ & $+37.1$ & $+43.5$ \\
      w/o motion selection & $-3.3$ & $+0.1$ & $-0.02$ & $-21.7$ & $-15.4$ \\
      w/o smoothing & $-3.3$ & $+0.1$ & $-0.02$ & $-13.9$ & $-14.1$ \\
      \midrule
      \multicolumn{6}{@{}l}{\emph{DA3-Nested}} \\
      Full method & $-0.7$ & $-0.6$ & $+0.38$ & $-26.3$ & $-14.0$ \\
      w/o motion averaging & $+2.8$ & $+2.6$ & $-0.80$ & $+14.0$ & $+2.3$ \\
      w/o rotation averaging & $-0.3$ & $-0.2$ & $+0.16$ & $-15.7$ & $-5.6$ \\
      w/o positioning & $-0.4$ & $-0.3$ & $+0.09$ & $-18.8$ & $-6.2$ \\
      w/o motion grouping & $-0.5$ & $-0.5$ & $+0.17$ & $-20.1$ & $-7.1$ \\
      w/o linked positioning & $-0.7$ & $-0.5$ & $+0.34$ & $-25.5$ & $-13.3$ \\
      translation averaging & $+2.2$ & $+2.8$ & $-0.49$ & $-5.5$ & $-3.1$ \\
      w/o motion selection & $-0.9$ & $+1.7$ & $+0.44$ & $-28.9$ & $-16.6$ \\
      w/o smoothing & $-0.5$ & $-0.4$ & $+0.30$ & $-17.1$ & $-11.4$ \\
      \midrule
      \multicolumn{6}{@{}l}{\emph{MegaSaM}} \\
      Full method & $-2.2$ & $-1.4$ & $+0.39$ & $-28.4$ & $-15.7$ \\
      w/o motion averaging & $-1.7$ & $-1.7$ & $+0.37$ & $-14.6$ & $-13.5$ \\
      w/o rotation averaging & $-0.9$ & $-0.8$ & $+0.06$ & $-19.1$ & $-8.3$ \\
      w/o positioning & $-0.5$ & $-0.4$ & $-0.01$ & $-18.5$ & $-5.4$ \\
      w/o motion grouping & $-0.8$ & $-0.6$ & $0.00$ & $-19.9$ & $-7.0$ \\
      w/o linked positioning & $-2.0$ & $-1.3$ & $+0.33$ & $-27.9$ & $-15.5$ \\
      translation averaging & $-3.1$ & $+0.5$ & $+0.69$ & $-26.7$ & $-21.5$ \\
      w/o motion selection & $-2.9$ & $-1.9$ & $+0.53$ & $-32.3$ & $-19.4$ \\
      w/o smoothing & $-1.7$ & $-0.8$ & $+0.37$ & $-15.3$ & $-11.8$ \\
      \bottomrule
    \end{tabular}
\end{table}

\begin{table*}[p]
    \caption{Additional ablations on Sintel (22 clips), cited in \cref{supp:impl}. Each entry is the change relative to the raw prediction, averaged over the three base models (\%; $\delta_{1.25}$ in percentage points). The last column is the gap-1 mACE on the 12 clips outside the development split (\cref{supp:protocol}). The second row re-runs the full method with recomputed tracks, as a reference for run-to-run variation.}
    \label{tab:ablations_additional}
    \centering
    \small
    \setlength{\tabcolsep}{5pt}
    \begin{tabular}{@{}lrrrrrr@{}}
      \toprule
       & \multicolumn{5}{c}{All 22 clips} & 12 clips \\
      \cmidrule(lr){2-6}\cmidrule(l){7-7}
       & \multicolumn{3}{c}{Accuracy} & \multicolumn{2}{c}{mACE} & mACE \\
      \cmidrule(lr){2-4}\cmidrule(lr){5-6}\cmidrule(l){7-7}
      Variant & AbsRel & logRMSE & $\delta_{1.25}$ & gap 1 & gap 4 & gap 1 \\
      \midrule
      Full method & $-2.3$ & $-0.7$ & $+0.25$ & $-26.0$ & $-15.6$ & $-30.5$ \\
      re-run, tracks recomputed & $-2.3$ & $-0.8$ & $+0.25$ & $-26.1$ & $-15.8$ & $-30.8$ \\
      \midrule
      \addlinespace
      \multicolumn{7}{@{}l}{\textit{Rotations}} \\
      chained rotations (\cref{tab:ablations}) & $-0.8$ & $0.0$ & $+0.06$ & $-15.5$ & $-6.4$ & $-16.0$ \\
      no rotation (translation only) & $-2.0$ & $-0.7$ & $+0.20$ & $-24.3$ & $-13.7$ & $-27.7$ \\
      Kabsch instead of SQPnP & $-2.1$ & $-0.7$ & $+0.23$ & $-24.9$ & $-14.5$ & $-29.0$ \\
      \addlinespace
      \multicolumn{7}{@{}l}{\textit{Depth for lifting and anchors}} \\
      SQPnP lift: plane depth & $-1.9$ & $-0.6$ & $+0.21$ & $-23.3$ & $-13.5$ & $-26.9$ \\
      SQPnP lift: repaired depth & $-2.3$ & $-0.8$ & $+0.25$ & $-26.4$ & $-16.2$ & $-31.0$ \\
      anchors: depth at the tracks & $-1.7$ & $-0.7$ & $+0.27$ & $-25.0$ & $-14.5$ & $-30.9$ \\
      w/o boundary repair & $-1.6$ & $-0.7$ & $+0.27$ & $-24.8$ & $-14.4$ & $-31.1$ \\
      \addlinespace
      \multicolumn{7}{@{}l}{\textit{Positioning scopes}} \\
      w/o single-piece solve & $-2.2$ & $-0.7$ & $+0.24$ & $-25.6$ & $-15.2$ & $-30.1$ \\
      group solve only & $-2.0$ & $-0.6$ & $+0.20$ & $-24.5$ & $-14.3$ & $-28.7$ \\
      \addlinespace
      \multicolumn{7}{@{}l}{\textit{Safeguards}} \\
      w/o motion selection & $-2.4$ & $0.0$ & $+0.32$ & $-27.6$ & $-17.2$ & $-32.7$ \\
      w/o image bound in smoothing & $-2.3$ & $-0.9$ & $+0.26$ & $-26.8$ & $-16.1$ & $-31.6$ \\
      \addlinespace
      \multicolumn{7}{@{}l}{\textit{Pose smoothing}} \\
      w/o smoothing & $-1.9$ & $-0.4$ & $+0.21$ & $-15.5$ & $-12.4$ & $-20.2$ \\
      local average instead of quadratic & $-2.4$ & $-0.8$ & $+0.28$ & $-23.8$ & $-16.2$ & $-29.6$ \\
      w/o smoothing, no rotation & $-1.6$ & $-0.4$ & $+0.14$ & $-12.9$ & $-10.5$ & $-16.3$ \\
      w/o smoothing, chained rotations & $0.0$ & $+0.6$ & $-0.01$ & $+1.2$ & $-1.6$ & $+4.0$ \\
      \addlinespace
      \multicolumn{7}{@{}l}{\textit{Transfer and pooling}} \\
      transfer with the cameras only & $+14.4$ & $+8.1$ & $-1.37$ & $-1.0$ & $+21.7$ & $+17.1$ \\
      mean instead of median & $-1.4$ & $-0.4$ & $+0.28$ & $-25.6$ & $-14.5$ & $-30.8$ \\
      depth-weighted mean (Robust CVD) & $-1.6$ & $-0.8$ & $+0.25$ & $-23.9$ & $-13.2$ & $-29.5$ \\
      canonical tracks only & $-2.1$ & $-0.7$ & $+0.18$ & $-22.5$ & $-13.6$ & $-24.3$ \\
      correcting the repaired depth & $+0.8$ & $+1.5$ & $+0.12$ & $-23.2$ & $-14.1$ & $-29.3$ \\
      \addlinespace
      \multicolumn{7}{@{}l}{\textit{Dense correction}} \\
      w/o distance fade & $-2.3$ & $-0.7$ & $+0.25$ & $-26.1$ & $-15.6$ & $-30.6$ \\
      w/o depth factor of the support & $-2.2$ & $-0.6$ & $+0.25$ & $-26.1$ & $-15.7$ & $-30.7$ \\
      w/o support $\phi$ & $-2.2$ & $-0.5$ & $+0.24$ & $-26.1$ & $-15.7$ & $-30.8$ \\
      Robust CVD depth weight & $-2.3$ & $-0.7$ & $+0.25$ & $-26.1$ & $-15.7$ & $-30.7$ \\
      3 nearest tracks, distance only & $-2.0$ & $-0.4$ & $+0.24$ & $-25.4$ & $-15.7$ & $-30.5$ \\
      \bottomrule
    \end{tabular}
\end{table*}

\begin{table*}[p]
    \caption{Runtime per clip in seconds (mean over clips), by stage. Prediction: the base model. Front end: dynamic mask and tracks. Pieces: boundary repair, piece decomposition, local planes and frame graph. Motion: relative rotations through motion selection. IPS: all stages after the prediction. Two NVIDIA RTX PRO 6000 GPUs for the prediction and the front end, one for the remaining stages, and 16 CPU cores, on a shared node. The IPS column is the sum of the stage columns after the prediction, and IPS / frame is IPS divided by the number of frames. DAVIS: the 10 full clips processed with all three base models (35--80 frames, mean 63); WorldTrack: the first 128 frames of each clip.}
    \label{tab:runtime}
    \centering
    \small
    \setlength{\tabcolsep}{4pt}
    \begin{tabular}{@{}llrrrrrrrrr@{}}
      \toprule
      Dataset & Model & Clips & Frames & Prediction & Front end & Pieces & Motion & Smooth.+TMC & IPS & IPS / frame \\
      \midrule
      DAVIS & VGGT-$\Omega$ & 10 & 63 & 3 & 342 & 41 & 24 & 8 & 415 & 6.6 \\
       & DA3-Nested & 10 & 63 & 28 & 367 & 41 & 24 & 7 & 439 & 7.0 \\
       & MegaSaM & 10 & 63 & 109 & 451 & 41 & 26 & 8 & 525 & 8.3 \\
      \midrule
      ADT & VGGT-$\Omega$ & 34 & 128 & 6 & 457 & 35 & 23 & 5 & 520 & 4.1 \\
       & DA3-Nested & 34 & 128 & 37 & 493 & 34 & 16 & 5 & 548 & 4.3 \\
       & MegaSaM & 34 & 128 & 193 & 642 & 33 & 15 & 5 & 695 & 5.4 \\
      \midrule
      Panoptic Studio & VGGT-$\Omega$ & 50 & 128 & 7 & 570 & 66 & 30 & 11 & 677 & 5.3 \\
       & DA3-Nested & 50 & 128 & 30 & 592 & 64 & 30 & 11 & 697 & 5.4 \\
       & MegaSaM & 50 & 128 & 190 & 761 & 70 & 30 & 12 & 873 & 6.8 \\
      \bottomrule
    \end{tabular}
\end{table*}

\section{Limitations}
\label{supp:limitations}
\paragraph{Runtime and hardware.}
We ran all videos on two NVIDIA RTX PRO 6000 Blackwell GPUs (96\,GB each) and 16 CPU cores, on a shared node. Two GPUs serve mainly to parallelize the base model's prediction and the front end, which takes most of the time; the remaining stages use one GPU. \Cref{tab:runtime} reports the runtime per stage. For example, on the 50 frames of DAVIS bear with VGGT-$\Omega$, the prediction takes 3\,s, the dynamic mask and tracks 239\,s, boundary repair, piece decomposition and the frame graph 35\,s, motion estimation 44\,s, and pose smoothing with the temporal median correction 19\,s, for 340\,s in total, over 70\% of it in the front end. Per frame, IPS takes 4--8\,s, less on the 128-frame clips of WorldTrack than on the shorter DAVIS clips. The stages after the front end take 7--16\% of the time (median per clip). Several base models already estimate what the front end computes, \eg MegaSaM predicts a motion probability map and computes optical flow for its consistent video depth stage, and reusing them would remove most of the runtime. We have not run IPS on a single GPU, but nothing in the method requires two.

\paragraph{Accuracy and coverage.}
IPS improves consistency much more than accuracy. It replaces the depth of each point by the median of the base model's own predictions, carried by the motion from nearby frames, so an error shared by all frames cannot be removed. For example, MegaSaM places the player close to the camera in Panoptic Studio basketball\_6 about 40\% too far relative to the player at the back, throughout the clip, and IPS leaves this error unchanged (\cref{supp:in_the_wild}). IPS also corrects depth only where the moving content is masked, tracked and assigned a selected motion. Objects that the mask misses, such as the cars of DAVIS (\cref{supp:dynamic_mask}), and thin or fast parts that are not tracked keep their raw depth, however inconsistent it is. Where the motion is estimated poorly, accuracy can degrade: the worst clip is Sintel's cave\_4 with VGGT-$\Omega$, whose logRMSE increases by 12\%. On static content that the mask includes by mistake, IPS can also reduce accuracy (\cref{supp:dynamic_mask}).

\paragraph{Headroom.}
Base models that are already very consistent leave little to correct. On Panoptic Studio, MegaSaM is the most consistent prediction we evaluate, and IPS improves it only at gap 1 ($-10.1\%$), leaving larger gaps nearly unchanged ($+0.3\%$ at gap 4).

\paragraph{Cameras.}
IPS keeps the cameras of the base model fixed and estimates the motion of each piece relative to them. Errors of the predicted cameras are therefore inherited, and they appear as motion of the pieces.

\section{Relation to 4D Tracking and Reconstruction}
\label{supp:4d}
\paragraph{Consistent 3D tracks.}
IPS corrects the depth of the tracked points of every piece, so lifting the tracks with the corrected depth and the base model's cameras gives 3D tracks of the moving content as a by-product, without a dedicated 3D tracker~\citep{xiao2025spatialtracker}. Their temporal consistency is what our metric measures. On the real-world subsets of WorldTrack~\citep{feng2025st4rtrack}, a benchmark for 3D tracking in world coordinates, IPS reduces the consistency error along the ground-truth 3D tracks by 27--46\% at gap 1 for every base model except MegaSaM on Panoptic Studio (\cref{supp:in_the_wild}), and the corrected trajectories follow the ground truth more closely (\cref{fig:trajectory}). We do not evaluate the standard 3D-tracking metrics or compare to dedicated 3D trackers, since IPS keeps the 2D tracks of its front end and changes only their depth.

\paragraph{4D reconstruction.}
Methods that reconstruct a dynamic scene as a whole, by fitting a 4D representation or fine-tuning a depth network per video~\citep{zhang2021consistent,som2024}, can enforce consistency on moving content directly, but they optimize per video and replace the base model's prediction. IPS addresses a different setting: a training-free correction applied after any base model that predicts depth and cameras, which keeps the detail of its prediction and changes only how it evolves over time.

\paragraph{Consistent tracks as supervision.}
The consistent 3D tracks produced by IPS require no ground truth. They could serve as pseudo-labels for training feed-forward models that are consistent on moving content, either as targets for the depth along tracks or as a temporal loss on the predicted 3D displacements, which we leave to future work.






\end{document}